\documentclass{article} 
\usepackage{iclr2027_conference,times}

\usepackage{amsmath,amsfonts,bm}

\newcommand{\Bhat}{\widehat B}
\newcommand{\Btilde}{\widetilde B}

\newcommand{\Cphys}{C_{\mathrm{phys}}}

\newcommand{\sigmaInj}{\sigma_{\mathrm{inj}}}
\newcommand{\sigmaSur}{\sigma_{\mathrm{sur}}}
\newcommand{\ddvol}{\,\mathrm d\operatorname{vol}}
\newcommand{\dd}{\,\mathrm d}
\newcommand{\eqnref}[1]{Eq.~(\ref{#1})}
\newcommand{\appref}[1]{App.~\ref{#1}}
\newcommand{\apprefs}[2]{App.~\ref{#1}--\ref{#2}}

\usepackage{tikz}

\newcommand{\sevenseg}[1]{%
\begin{tikzpicture}[
    x=0.075em,
    y=0.072em,
    baseline=0.15ex,
    seg/.style={line width=0.85pt,line cap=round}
]
\def\a{0}\def\b{0}\def\c{0}\def\d{0}\def\e{0}\def\f{0}\def\g{0}

\ifcase#1
  \def\a{1}\def\b{1}\def\c{1}\def\d{1}\def\e{1}\def\f{1}
\or
  \def\b{1}\def\c{1}
\or
  \def\a{1}\def\b{1}\def\d{1}\def\e{1}\def\g{1}
\or
  \def\a{1}\def\b{1}\def\c{1}\def\d{1}\def\g{1}
\or
  \def\b{1}\def\c{1}\def\f{1}\def\g{1}
\or
  \def\a{1}\def\c{1}\def\d{1}\def\f{1}\def\g{1}
\or
  \def\a{1}\def\c{1}\def\d{1}\def\e{1}\def\f{1}\def\g{1}
\or
  \def\a{1}\def\b{1}\def\c{1}
\or
  \def\a{1}\def\b{1}\def\c{1}\def\d{1}\def\e{1}\def\f{1}\def\g{1}
\or
  \def\a{1}\def\b{1}\def\c{1}\def\d{1}\def\f{1}\def\g{1}
\fi

\ifnum\a=1 \draw[seg] (1,10)--(5,10); \fi
\ifnum\b=1 \draw[seg] (6,9)--(6,6);  \fi
\ifnum\c=1 \draw[seg] (6,4)--(6,1);  \fi
\ifnum\d=1 \draw[seg] (1,0)--(5,0);   \fi
\ifnum\e=1 \draw[seg] (0,4)--(0,1);   \fi
\ifnum\f=1 \draw[seg] (0,9)--(0,6);   \fi
\ifnum\g=1 \draw[seg] (1,5)--(5,5);   \fi

\path (0,0) rectangle (6,10);
\end{tikzpicture}%
}

\def\figref#1{Fig.~\ref{#1}}

\def\secref#1{Sec.~\ref{#1}}
\newcommand{\secrefs}[2]{Sec.~\ref{#1}--\ref{#2}}

\def\eqref#1{equation~\ref{#1}}

\def\1{\bm{1}}

\DeclareMathAlphabet{\mathsfit}{\encodingdefault}{\sfdefault}{m}{sl}
\SetMathAlphabet{\mathsfit}{bold}{\encodingdefault}{\sfdefault}{bx}{n}

\usepackage{hyperref}
\usepackage{url}
\usepackage{cleveref}

\usepackage[font=small]{caption}
\usepackage{rpm_SIunits}
\usepackage{rpm_acronyms}
\usepackage{rpm_math}
\usepackage{rpm_misc}

\usepackage{makecell}
\usepackage{stfloats} 
\usepackage{multirow}
\usepackage{subcaption}
\usepackage{algorithm}
\usepackage{booktabs}
\usepackage{algpseudocode}
\usepackage{graphicx}

\usepackage{wrapfig}
\usepackage{soul,color}
\usepackage{lipsum}
\usepackage{dsfont}

\newtheorem{theorem}{Theorem}

\newtheorem{corollary}[theorem]{Corollary}

\usepackage{longtable,tabularx,array,placeins}

\usepackage{xcolor}
\usepackage{colortbl}

\title{Quotients Beyond Explicit Group Actions: Learning Variable Equivalence with Local Geometry}

\author{
Tai Hyoung Rhee$^{1}$ \quad
Chaehyeon Song$^{1}$ \quad
Maani Ghaffari$^{2}$ \quad
Ayoung Kim$^{1,\dagger}$ \\
$^{1}$Department of Mechanical Engineering, Seoul National University \\
$^{2}$Naval Architecture and Marine Engineering and Robotics, University of Michigan \\
\texttt{\{williamrhee,chaehyeon,ayoungk\}@snu.ac.kr, maanigj@umich.edu}
}
\iclrfinalcopy 
\begin{document}

\maketitle
\begingroup
\renewcommand{\thefootnote}{\fnsymbol{footnote}}
\footnotetext[2]{Corresponding author.}
\endgroup

\begin{abstract}
\label{abstract}

Learning equivalence classes removes redundancy by identifying different realizations that represent the same input.
Existing group-based equivalence methods accommodate redundant variation through a shared transformation structure, using explicit group actions to define both the equivalence classes and their quotient geometry.
This restricts the resulting equivalence to classes generated by that action, limiting task-, context-, and realization-dependent or non-geometric equivalence.
We propose a novel approach to representation learning that learns a quotient map directly from observed outcomes, without requiring an explicit group action to characterize equivalence, by assigning shared coordinates to equivalent realizations.
In continuous domains, the learned quotient map realizes equivalence classes as smooth level sets, with its differential and the Riemannian metric defining the tangent spaces and orthogonal decomposition, yielding a local quotient geometry.
We use this geometry with flow matching to generate preferred realizations within fixed equivalence classes and to define consistent motion across changing classes.
Experiments show that the learned quotient captures equivalence across both image and language domains, while articulated system experiments demonstrate generation and dynamics on the learned quotient geometry.

\end{abstract}
\section{Introduction}
\label{sec:introduction}

Understanding equivalence classes in data is a fundamental capability in representation learning, as it enables efficiency by collapsing redundancy. Equivalence can remove redundant variation, reduce effective dimension, and improve data efficiency and generalization when learning from data.
This idea appears across diverse fields, including Group equivariant convolutional
neural networks for vision \citep{cohen2016group}, graph learning \citep{maron2019invariant}, molecular modeling \citep{satorras2021n}, and matrix groups for physical systems \citep{finzi2021emlp,deng2021vector,pmlr-v235-lin24aa,kim2026equivariant}, where different realizations may represent the same object or result.
Early approaches use data augmentation to encourage consistency across selected transformations \citep{chen2020group}, while group-equivariant models build transformations such as rotation and translation directly into the architecture \citep{cohen2016group,weiler2019general}.
Group-based quotient models go further by introducing an equivalence class as a set of realizations whose differences do not matter, and represent the entire class as a single element \citep{wang2022equivariant,huh2023isometric,xu2026quotient}. 
By collapsing equivalent realizations, quotient-space removes redundant distinctions, reducing the effective dimension.
These approaches are applicable when an appropriate global transformation group is known in advance.

However, many task-dependent equivalences between realizations do not admit a single known group action that is globally valid.
For example, a manipulation task may admit disconnected families of valid realizations, such as handle and body grasps of a mug.
Equivalence may also not be explicitly geometric, as in language, where questions with different syntax and compositional structure can induce the same answer.
Moreover, the equivalence classes can change with the task and context, as two arm configurations can be equivalent when only end-effector position matters, but distinct when orientation is also required by the task.
Context-wise, vertical and horizontal reflections keep digits \(2\) and \(5\) distinct in ordinary typography, but swap their identities on a seven-segment display (\sevenseg{2}, \sevenseg{5}).
Even within a fixed task and context, the changes that preserve the outcome can also depend on the current realization, as the same reflections on a segment display may preserve identities for other digits.
A single predefined group action can therefore be too restrictive to capture all valid equivalences, yet too permissive when locally valid transformations are imposed across the full problem \citep{petrache2023approximation}.

This limitation is not resolved simply by learning the transformation structure instead of specifying it.
Learned alignment methods still relate inputs through a chosen transformation family~\citep{jaderberg2015spatial}, while canonicalization and frame-based methods retain an underlying group action~\citep{kaba2023canonicalization,puny2022frame}.
Thus, equivalence remains restricted only to class structures generated by the assumed transformation group.
Representation-level objectives~\citep{khosla2020supervised,zha2023rank}, latent state models~\citep{gelada2019deepmdp}, and bisimulation-based methods~\citep{zhang2021bisimulation} can identify invariance or task-relevant similarity, but do not explicitly construct the local geometry of the resulting equivalence classes.
\textbf{The gap:} What remains missing is a construction that identifies equivalent realizations without requiring restrictive transformations between them, while providing local quotient geometry in continuous domains.

Our key observation is that task-relevant behavior itself induces equivalence, and realizations are equivalent when they produce the same relevant outcome. This avoids specifying transformations between them, but defining the relation alone does not produce a useful representation. \mbox{\textbf{The challenge}} is to group equivalent realizations while keeping different outcomes distinguishable and, in continuous domains, to recover how realizations can vary locally without changing the outcome. 
We address both by learning a quotient map whose level sets represent the equivalence classes.
When the realization space and learned map are smooth with locally constant rank, these level sets form local fibers and the differential separates outcome-preserving from outcome-changing directions.
This local construction requires no global group action or connected equivalence classes, allows rank to vary across regular regions, and recovers the group-based case when fibers coincide with group orbits.
\textbf{Our contributions} are:
\begin{enumerate}
    \item \emph{Outcome-defined quotient representations beyond explicit group actions.} We learn shared coordinates for realizations with the same task-relevant outcome, accommodating non-geometric and task-, context-, or realization-dependent equivalence.
    \item \emph{Geometry from the learned quotient map.} Where the learned map realizes the behavior relation and has locally constant rank, its level sets model the equivalence classes and its differential identifies behavior-preserving and behavior-changing directions.
    \item \emph{Fiber-preserving generation and projectable motion.} Implicit decoders and a target law with the required geometric corrections enable cost-sensitive flow matching within fixed fibers and requested motion across changing fibers.
\end{enumerate}
Image, language, and robotic experiments evaluate the representation, local geometry, probability assignment, and dynamics.

\section{Background}
\label{sec:background}

\subsubsubsection{\textbf{Equivalence and invariance.}}
\label{sec:bg-equivalence}
Let $\mathcal{X}$ be a set and let a group $G$ act on $\mathcal{X}$.
The action assigns $g\cdot x\in\mathcal{X}$ to each $g\in G$ and $x\in\mathcal{X}$, satisfying
$e\cdot x=x, (g_1g_2)\cdot x=g_1\cdot(g_2\cdot x),$
where $e$ is the identity element.
The orbit of $x$ is $G\cdot x=\{g\cdot x\mid g\in G\}$.
A map $f:\mathcal{X}\rightarrow\mathcal{Y}$ is \emph{invariant} if
$f(g\cdot x)=f(x)$,
and when $G$ also acts on $\mathcal{Y}$, it is \emph{equivariant} if
$f(g\cdot x)=g\cdot f(x)$
These properties are commonly encouraged through data augmentation or imposed through group-equivariant architectures~\citep{cohen2016group}.

\subsubsubsection{\textbf{Quotient spaces and quotient manifolds.}}
\label{sec:bg-quotient}
When a group $G$ acts on $\mathcal{X}$, the action induces an equivalence relation
$x\sim_G x' \Longleftrightarrow \exists\, g\in G \textit{ such that } x'=g\cdot x$.
The equivalence class of $x$ is $    [x]_G
    =
    G\cdot x
    =
    \{g\cdot x\mid g\in G\}.$
The corresponding quotient space is
\vspace{-0.5mm}
\begin{equation}
    \mathcal{Q}
    =
    \mathcal{X}/G
    =
    \{G\cdot x\mid x\in\mathcal{X}\},
    \qquad
    \pi(x)=G\cdot x,
    \label{eq:bg-group-quotient}
\vspace{-0.5mm}
\end{equation}
where $\pi:\mathcal{X}\rightarrow\mathcal{Q}$ is the canonical projection.
Thus, each element of the quotient represents an entire orbit rather than an individual realization.
The quotient therefore represents the intrinsic variability of the system after collapsing symmetry-related degrees of freedom, reducing the redundancy in both representation learning and generative modeling~\citep{huh2023isometric,xu2026quotient}.

When a Lie group $G$ acts smoothly, freely, and properly on a smooth manifold $\mathcal{M}$, the orbit space $\mathcal{M}/G$ inherits a smooth quotient-manifold structure under standard regularity conditions~\citep{lee2012smooth,xu2026quotient}.

\subsubsubsection{\textbf{Conditional flow matching.}}
\label{sec:bg-flow}
Flow matching learns a time-dependent vector field whose ordinary differential equation transports a source distribution to a target distribution~\citep{lipman2023flow,chen2024riemannian}.
For independent samples $a_0\sim p_0$ and $a_1\sim p_1(\cdot\mid\zeta)$, a standard conditional path is
\vspace{-1mm}
\begin{equation}
    a_t=(1-t)a_0+t a_1,
    \qquad
    \dot a_t=a_1-a_0.
    \label{eq:bg-fm-path}
\vspace{-1mm}
\end{equation}
A velocity model $v_\theta(a,t,\zeta)$ is trained with
\vspace{-1mm}
\begin{equation}
    \mathcal{L}_{\mathrm{CFM}}
    =
    \mathbb{E}
    \left[
        \left\|
            v_\theta(a_t,t,\zeta)-(a_1-a_0)
        \right\|_2^2
    \right].
    \label{eq:bg-cfm}
\vspace{-1mm}
\end{equation}
At the population optimum, $v^\star(a,t,\zeta)=\mathbb{E}[a_1-a_0\mid a_t=a,t,\zeta]$, and integrating $\dot a_t=v_\theta(a_t,t,\zeta)$ defines the corresponding transport.
Riemannian flow matching extends this construction to prescribed manifold geometries~\citep{chen2024riemannian}.
\section{Methods}
\label{sec:methods}

\begin{figure*}[t]
    \centering
    \includegraphics[width=0.95\textwidth]{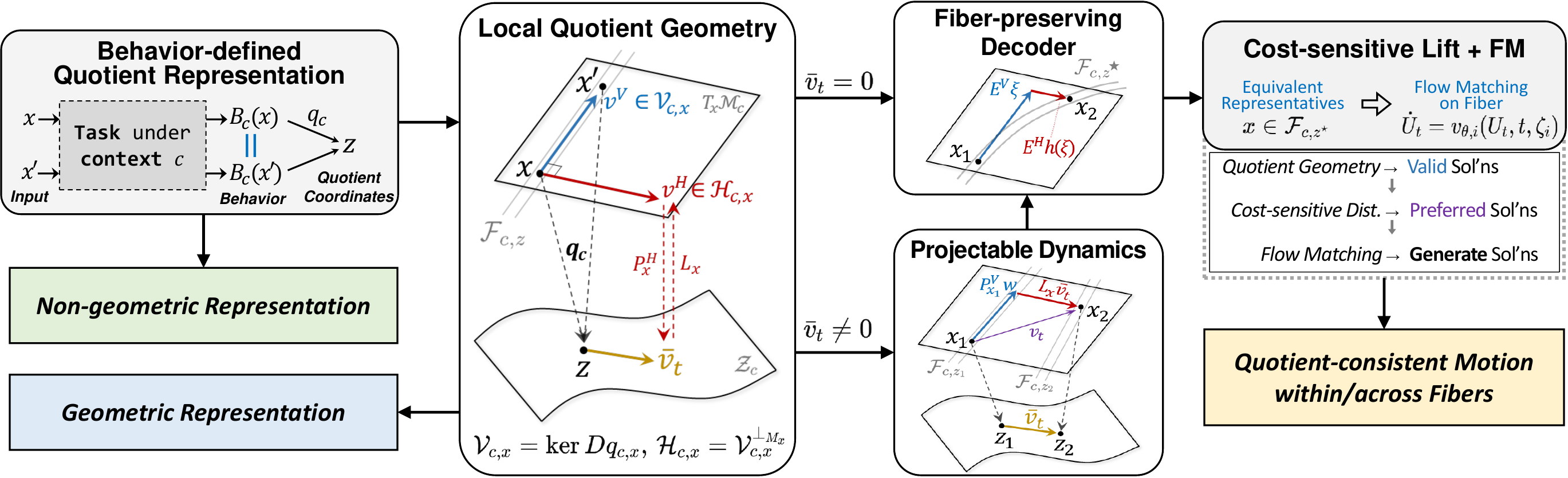}
    \vspace{-3mm}
    \caption{
    \textbf{Method Overview.}
    Task-relevant behavior defines equivalence, and a learned quotient map assigns equivalent realizations shared coordinates. For smooth realizations, $Dq$ induces local quotient geometry.
    When $\bar{v}_t=0$, a fiber-preserving decoder enables cost-guided flow matching within a selected fiber.
    When $\bar{v}_t\neq0$, projectable dynamics enable flow matching along changing fibers while enforcing shared quotient motion.
    }
    \label{fig:method_overview}
    \vspace{-5mm}
\end{figure*}

As illustrated in \figref{fig:method_overview}, our method first defines equivalence through task-relevant behavior and learns a shared coordinate for each equivalence class (\secref{sec:methods:behavior}-\secref{sec:methods:quotient}).
This set-level construction applies across domains without requiring geometric structure.
With smooth realization space, the differential of the same learned map further reveals how equivalent realizations vary locally, yielding a local quotient geometry (\secref{sec:methods:geometry}).
We use this geometry to shape representations and, when equivalence classes contain continuous degrees of freedom, to construct generation for static and dynamic quotient coordinates (\secref{sec:methods:decoder}-\secref{sec:methods:dynamics})


\subsection{Behavior-dependent equivalence}
\label{sec:methods:behavior}

Let $\mathcal{X}_c$ and $\mathcal{B}_c$ denote the set of inputs and resultant behaviors under context $c$, respectively, and let
$B_c:\mathcal{X}_c\rightarrow\mathcal{B}_c$ denote the \emph{task-relevant behavior map}, 
which summarizes the result of $x$ that is relevant under context $c$.
We define
\vspace{-1mm}
\begin{equation}
    x\sim_c x'
    \quad\Longleftrightarrow\quad
    B_c(x)=B_c(x').
    \label{eq:method-behavior-equivalence}
    \vspace{-1mm}
\end{equation}
Since equality in $\mathcal{B}_c$ is reflexive, symmetric, and transitive, the relation induced by $B_c$ is an equivalence relation. Its equivalence classes
$[x]_c=\{x'\in\mathcal{X}_c\mid x'\sim_c x\}$
partition $\mathcal{X}_c$. The resulting quotient is the set of these classes
\vspace{-1mm}
\begin{equation}
    \mathcal{Q}_c
    =
    \mathcal{X}_c/{\sim_c}
    =
    \{[x]_c\mid x\in\mathcal{X}_c\},
    \label{eq:method-quotient-set}
\vspace{-1mm}
\end{equation}
with canonical projection $\pi_c(x)=[x]_c$.
This set-level quotient requires only the equivalence relation and therefore does not
require a group action, topology, or smooth structure.
Behavior definitions for each application and their estimation from finite observations are detailed in \appref{app:behavior}.


\subsection{Learning a quotient representation}
\label{sec:methods:quotient}

With the equivalence classes defined, we seek to assign each class a common coordinate while preserving distinctions between classes.
Accordingly, we seek a quotient map $q_c:\mathcal X_c\rightarrow\mathcal Z_c$, where the quotient coordinate space $\mathcal Z_c:=q_c(\mathcal X_c)\subseteq\mathbb R^m$ provides coordinates for the quotient, such that
\begin{equation}
    q_c(x)=q_c(x')
    \quad\Longleftrightarrow\quad
    x\sim_c x'.
    \label{eq:method-q-equivalence}
\end{equation}
Under this condition, $q_c$ assigns a single coordinate to each equivalence class and distinct coordinates to distinct classes, inducing a well-defined bijection from the quotient set to the quotient coordinate space, $\bar q_c:\mathcal Q_c\rightarrow\mathcal Z_c$, given by $\bar q_c([x]_c)=q_c(x)$.
\eqnref{eq:method-q-equivalence} is a learning objective rather than an assumed property of the fitted map. The geometry below is defined by the learned $q_c$ and evaluated against behavior empirically.
We instantiate $q_c$ differently across domains: a normalized context-conditioned encoder for images (\secref{sec:experiments:representation}), a low-dimensional projection of predicted behavior for language (\secref{sec:experiments:language}), and learned outcome maps for articulated systems (\secrefs{sec:experiments:planar}{sec:experiments:dynamics}).
Each domain uses a separately trained model, with domain-specific objectives detailed in \apprefs{app:representation}{app:spatial}.


\subsection{Local quotient geometry}
\label{sec:methods:geometry}

With smooth realization space, local quotient geometry is required to turn equivalence from a set-level partition into a continuous structure that describes how each equivalence class is locally organized.
Assume $\mathcal M_c\subseteq\mathcal X_c$ is a $k$-dimensional smooth manifold embedded in an ambient $\mathbb R^D$ and equipped with a Riemannian metric $M_x$.
We obtain the local geometry from the differential of the learned quotient map $q_c$ and the Riemannian metric, which together identify the tangent directions of equivalence classes and their orthogonal decomposition.

We explicitly assume that each local construction, including each decoder, operates on an open region $U_i\subseteq\mathcal M_c$ where $q_c$ is $C^2$ and $\operatorname{rank}Dq_c(x)=r_i$ throughout $U_i$.
For notational simplicity, we write $r=r_i$ within each region.
The constant-rank theorem then implies that the level sets of $q_c$ are locally smooth manifolds of dimension $k-r$~\citep{lee2012smooth}.
When $q_c$ realizes the behavior-defined equivalence relation, these manifolds locally coincide with its equivalence classes.
Rank may differ across regions, but local decoders do not extend through rank-changing boundaries.
The case $r_i=k$ is also admissible, yielding zero-dimensional local fibers that require no continuous within-fiber generation.
Within each region, we continue to write $q_c$ for its restriction.

For a quotient coordinate $z\in\mathcal Z_c$, the equivalence fiber $\mathcal F_{c,z}$ is the set of $x$ mapped to $z$, with dimension defined locally on each regular region,
\begin{equation}
    \mathcal{F}_{c,z}
    =
    q_c^{-1}(z)=\{x\in\mathcal{M}_c \mid q_c(x)=z\},
    \qquad
    \dim\mathcal{F}_{c,z}=k-r.
    \label{eq:method-fiber}
\end{equation}
For a smooth submersion, the null space of $Dq_{c,x}$ is the tangent space of the fiber and defines the \emph{vertical space} $\mathcal V_{c,x}$. Following the standard vertical-horizontal decomposition for Riemannian quotients \citep{lee2018riemannian}, its metric $(M_x)$-orthogonal complement defines the \emph{horizontal space} $\mathcal H_{c,x}$:
\begin{equation}
    \mathcal{V}_{c,x}
    =
    T_x\mathcal{F}_{c,q_c(x)}
    =
    \ker Dq_{c,x},
    \qquad
    \mathcal{H}_{c,x}
    =
    \mathcal{V}_{c,x}^{\perp_{M_x}}.
    \label{eq:method-splitting}
\end{equation}
Vertical directions preserve the quotient coordinate to first order, while horizontal directions capture the complementary quotient-changing variation.
Since the vertical spaces are kernels of the differential of a single constant-rank map $q_c$, they form an integrable distribution tangent to its fibers.
Thus, these local invariant directions belong to coherent equivalence manifolds rather than defining independent pointwise subspaces.
See \appref{app:integrability} for details.


\paragraph{Projectors and horizontal lift.}
Following the standard vertical-horizontal decomposition for smooth submersions~\citep{lee2018riemannian}, we construct the corresponding operators from the learned map $q_c$.
Let $S_x\in\mathbb R^{D\times k}$ be an $M_x$-orthonormal basis of $T_x\mathcal M_c$, so that $\delta x=S_x\xi$ represents a tangent vector in local coordinates $\xi\in\mathbb R^k$.
We set $A_x=Dq_{c,x}S_x$, the quotient differential expressed in these tangent coordinates.
On a regular rank-$r$ region, we use $r$-dimensional local coordinates on the image of $q_c$ and continue to write $q_c$ for this coordinate representation. Then $A_x\in\mathbb R^{r\times k}$ has full row rank, so $A_xA_x^\top$ is invertible, with details in \appref{app:integrability}. On such regular regions,
\begin{equation}
    L_x
    =
    S_xA_x^\top(A_xA_x^\top)^{-1}, \qquad
    P_x^{H}
    =
    L_xA_xS_x^\top M_x, \qquad
    P_x^{V}
    =
    S_xS_x^\top M_x-P_x^{H}.
    \label{eq:method-projectors}
\end{equation}
In practice, vertical and horizontal frames are computed by SVD of the local quotient differential \(A_x=Dq_{c,x}S_x\), rather than an ambient \(D\times D\) decomposition.
Here $P_x^V$ and $P_x^H$ are the metric projectors onto the vertical and horizontal spaces, respectively, and $L_x$ is the horizontal lift from quotient coordinates to $T_x \mathcal{M}_c$.
They satisfy $Dq_{c,x}L_x=I_r$ and $Dq_{c,x}P_x^V=0$, so $L_x$ realizes a specified quotient velocity while $P_x^V$ isolates motion within the current equivalence class.


\subsection{Fiber-preserving decoder}
\label{sec:methods:decoder}

When the fiber dimension $k-r>0$, each fiber contains continuous degrees of freedom that can be used in two settings.
Following \figref{fig:method_overview}, we first consider generation within a static equivalence class $(\bar{v}_t=0)$, and then extend it to dynamic quotient coordinates $(\bar{v}_t\neq0)$.

For a fixed quotient coordinate $z^\star$, generation should vary the realization while preserving $q_c(x)=z^\star$.
As illustrated in \figref{fig:method_overview}, the vertical space describes the fiber only infinitesimally, so a finite displacement along a vertical direction can leave the curved fiber.
We therefore construct a local fiber-preserving decoder that corrects for fiber curvature while mapping finite local coordinates to realizations.
For decoder $i$ anchored at $x_i\in\mathcal F_{c,z^\star}$, let $\Psi_i$ be a local manifold parameterization centered at $x_i$, and let $E_i^V,E_i^H$ be orthonormal bases of the vertical and horizontal coordinate spaces.
We introduce unconstrained coordinates $u\in\mathbb R^{k-r}$ and map them to bounded vertical displacements $\xi=\varrho_i(u)$, so generation can operate in Euclidean coordinates without leaving the decoder's valid local neighborhood.
The term $E_i^V\xi$ moves along the local vertical directions, while a horizontal correction $E_i^Hh_i(\xi)$ compensates for fiber curvature.
Thus,
\vspace{-1mm}
\begin{equation}
    \varphi_i(u)
    =
    \Psi_i\!\left(E_i^V\xi+E_i^Hh_i(\xi)\right),
    \qquad
    q_c(\varphi_i(u))=z^\star.
    \label{eq:method-decoder}
    \vspace{-1mm}
\end{equation}
The correction $h_i(\xi)$ is obtained by solving
$q_c(\Psi_i(E_i^V\xi+E_i^Hh_i(\xi)))=z^\star$.
When the horizontal Jacobian is nonsingular at the anchor, the implicit function theorem guarantees a local correction.
Unlike finite tangent displacements, this correction preserves the learned fiber (Thm.~\ref{thm:decoder}; \appref{app:decoder-proof}).


\subsection{Cost-sensitive fiber distribution and Flow Matching within fiber}
\label{sec:methods:law}

The decoder identifies valid alternative realizations for a selected quotient coordinate, while preference among them depends on external criteria, such as feasibility and physical cost.
We therefore define a target distribution over the selected fiber.
A reference density $p_{\rm ref}$ on $\mathcal M_c$ specifies the baseline weighting of realizations, while the feasible set $\mathcal A_c$ restricts the distribution to valid solutions.
The physical cost $\Cphys$ then favors lower-cost solutions, with temperature $\tau>0$ controlling the strength of this preference.
The resulting cost-sensitive fiber distribution has density
\vspace{-1mm}
\begin{equation}
    p_z^\star(x)
    =
    \frac{
        \mathbf 1_{\mathcal A_c}(x)p_{\rm ref}(x)e^{-\Cphys(x)/\tau}
    }{
        Z(z)J_q(x)
    },
    \qquad
    x\in\mathcal F_{c,z},
    \label{eq:method-gibbs}
    \vspace{-1mm}
\end{equation}
where $Z(z)$ is a finite positive normalizer 
and $J_q^{-1}$ is the coarea factor accounting for the local volume change when conditioning the reference density onto the fiber.

Generation operates in the local decoder coordinates $u$, so the target distribution on the fiber must be expressed in these coordinates.
Accounting for the decoder-induced volume and overlap between local parameterizations gives
\vspace{-1mm}
\begin{equation}
    p_{1,i}(u)
    \propto
    \alpha_i(\varphi_i(u))
    p_z^\star(\varphi_i(u))
    \sqrt{\det G_i(u)},
    \qquad
    G_i(u)=D\varphi_i(u)^\top M_{\varphi_i(u)}D\varphi_i(u).
    \label{eq:method-coordinate-target}
    \vspace{-1mm}
\end{equation}
where $G_i(u)$ is the metric induced by decoder $\varphi_i$ and $\alpha_i$ corrects overlap between local decoder regions.
The resulting coordinate distributions, together with the learned probabilities of selecting each local decoder, define the targets used for generation.
Details and derivations are in \appref{app:chart-proof}.

\paragraph{Flow matching within fiber}
Having defined the target distribution in decoder coordinates, we use flow matching to sample from it.
For a fixed quotient coordinate $z^\star$, Gaussian source coordinates $U_0$ and targets $U_1\sim p_{1,i}$ define
$U_t=(1-t)U_0+tU_1$, and we integrate
\vspace{-1mm}
\begin{equation}
    \dot U_t
    =
    v_{\theta,i}(U_t,t,\zeta_i),
    \qquad
    X_1=\varphi_i(U_1).
    \label{eq:method-fm-sampler}
\vspace{-1mm}
\end{equation}
Since $q_c(\varphi_i(u))=z^\star$, the generated realization remains on the selected fiber while flow matching learns the desired distribution among its representatives.



\subsection{Projectable dynamics for dynamic quotient}
\label{sec:methods:dynamics}

For dynamic quotient coordinates $(\bar{v}_t\neq0)$, the realization dynamics must instead move between fibers while remaining well defined at the quotient level.
Equivalent realizations may follow different trajectories in realization space, but they must induce the same velocity of their shared quotient coordinate.
This consistency across equivalent representatives is the \emph{projectability} condition
\vspace{-0.5mm}
\begin{equation}
    Dq_{c,x}v_t(x)
    =
    \bar v_t(q_c(x)).
    \label{eq:method-projectability}
    \vspace{-0.5mm}
\end{equation}
We enforce this condition by decomposing the realization-space velocity as
\vspace{-1mm}
\begin{equation}
    v_\theta(x,t)
    =
    \underbrace{L_x\bar v_\theta(q_c(x),t)}_{\text{inter-fiber}}
    +
    \underbrace{P_x^Vw_\theta(x,t)}_{\text{intra-fiber}}.
    \label{eq:method-velocity}
\vspace{-1mm}
\end{equation}
Here $L_x$ lifts the shared quotient velocity, while $P_x^V$ restricts auxiliary motion to the current fiber.
Since $Dq_{c,x}L_x=I$ and $Dq_{c,x}P_x^V=0$, \eqnref{eq:method-velocity} is projectable by construction.
Under unique flows on a common regular region, equivalent initial realizations therefore follow the same quotient trajectory (Thm.~\ref{thm:projectability}), with group-equivariant flow recovered as a special case (Cor.~\ref{cor:group}).

\paragraph{Flow matching across fibers}
For a dynamic quotient path $z_s$, we use a time-dependent decoder satisfying
$q_c(\varphi_{i,s}(u))=z_s$ and perform flow matching in its local coordinates,
\vspace{-1mm}
\begin{equation}
    \dot U_s
    =
    v_{\theta,i}(U_s,s,\zeta_i),
    \qquad
    X_s=\varphi_{i,s}(U_s),
    \qquad
    Dq_{c,X_s}\dot X_s=\dot z_s.
    \label{eq:method-moving-flow}
\vspace{-1mm}
\end{equation}
Thus the changing decoder enforces the requested quotient trajectory, while flow matching determines how the representative varies within the corresponding moving fibers.
In practice, we first fit and freeze the outcome map, construct local fiber charts, and compute cost-weighted target distributions with geometric corrections.
We then train chart-selection probabilities and conditional flow-matching velocities. At inference, we sample charts, integrate the learned flows, implicitly decode the resulting coordinates, and check feasibility.
Implementation details are provided in \appref{app:flow-proof} and \appref{app:spatial-dynamic-flow}.





\section{Experiments}
\label{sec:experiments}

\begin{figure*}[t]
    \centering
    
    \begin{subfigure}[t]{0.216\textwidth}
        \centering
        \includegraphics[width=\linewidth]{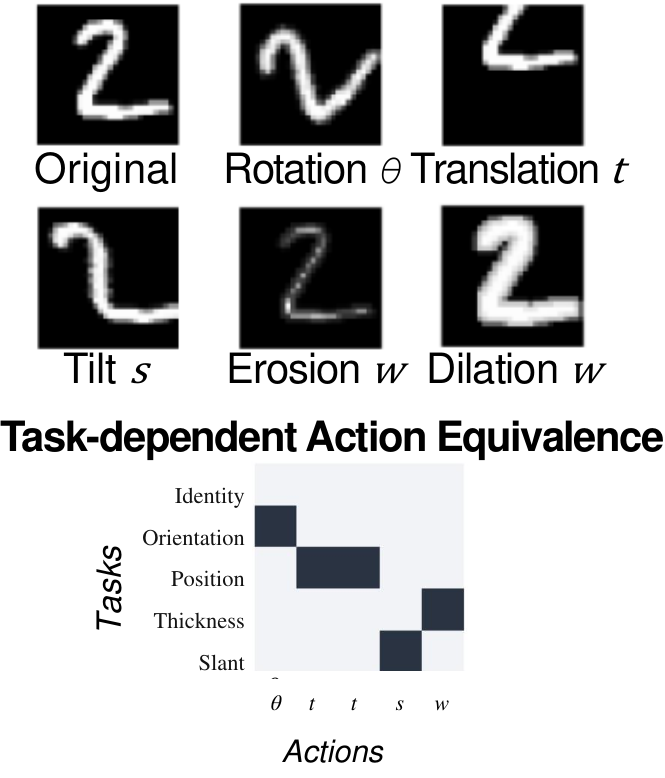}
        \caption{{\fontsize{8}{9}\selectfont\textbf{MNIST Experiment}}}
        \label{subfig:mnist}
    \end{subfigure}
    \hspace{0.008\textwidth}
    \begin{subfigure}[t]{0.380\textwidth}
        \centering
        \includegraphics[width=\linewidth]{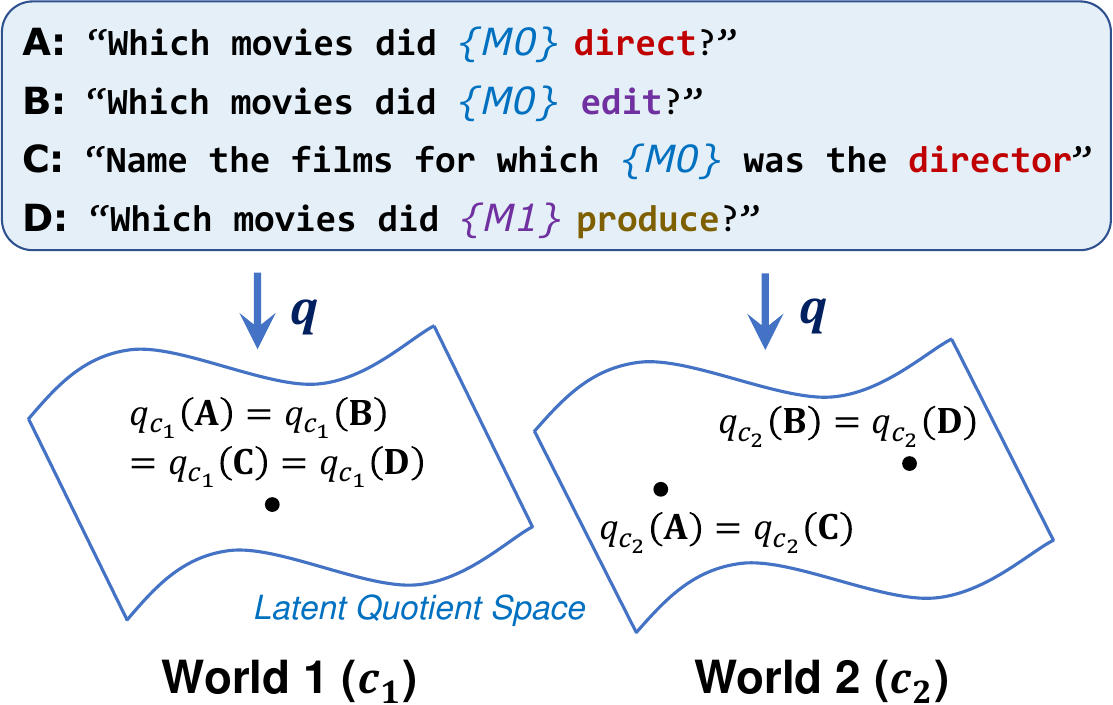}
        \caption{{\fontsize{8}{9}\selectfont\textbf{Language Experiment}}}
        \label{subfig:language}
    \end{subfigure}
    \hspace{0.008\textwidth}
    \begin{subfigure}[t]{0.358\textwidth}
        \centering
        \includegraphics[width=\linewidth]{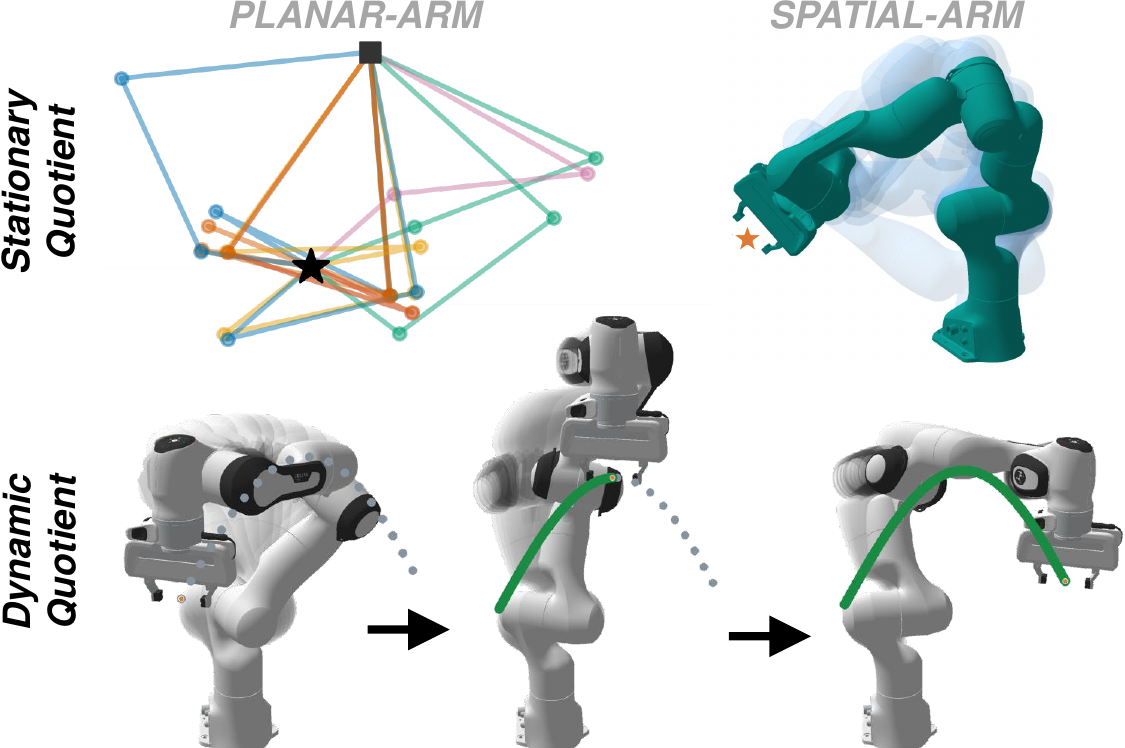}
        \caption{{\fontsize{8}{9}\selectfont\textbf{Planar-/Spatial-Arm Experiment}}}
        \label{subfig:arm}
    \end{subfigure}
    \vspace{-1mm}
    \caption{\textbf{Experimentation across domains.}
    \textbf{(a)} Image transformations preserve different task-relevant properties, making equivalence task-dependent.
    \textbf{(b)} Language behavior is observed through answer patterns across finite worlds, while executable certificates define positive equivalence.
    \textbf{(c)} Arm configurations share either a static target or a dynamic quotient trajectory. Translucent configurations show all sampled representatives.}
    \label{fig:experiment_overview}
    \vspace{-3mm}
\end{figure*}

The following experiments instantiate complementary layers of the framework rather than a single common benchmark: images test local quotient geometry (\figref{subfig:mnist}), language tests the set-level construction without smooth realization space (\figref{subfig:language}), and 2D planar and 3D spatial articulated systems test fiber-preserving generation under static and dynamic quotient coordinates (\figref{subfig:arm}), with the same generation applied to images (\figref{fig:mnist-generation}).

\subsection{Task-dependent local geometry}
\label{sec:experiments:representation}

For MNIST, we instantiate the learned quotient map $q_c$
with the normalized output
$\bar E_c(I)=E_c(I)/\max(\|E_c(I)\|,10^{-8})$
of a context-conditioned encoder $E_c(I)\in\mathbb R^{64}$,
trained on transformed MNIST digits~\citep{lecun1998gradient}.
We evaluate this representation on separate MNIST images
under seven behavior definitions.
All retain digit identity while selectively retaining orientation, position, thickness, or slant, making the same transformation behavior-preserving or changing depending on context and, in one state-dependent setting, image region.
For instance, rotation should be ignored when only identity matters, but retained when orientation also matters (\figref{subfig:mnist}).
Training combines task, contrastive, and response losses to preserve behavioral distinctions, with encoder-Jacobian losses ($\mathcal L_J$) suppressing sensitivity along behavior-preserving directions while retaining sensitivity along behavior-changing directions.
Auxiliary projector/dimension, finite-perturbation, and transition losses ($\mathcal L_T$) encourage correct local rank and geometric consistency across equivalent realizations.
The transition losses use known transformation coordinates, with full objectives, motivations, coefficients, and weight-sensitivity analyses detailed in \appref{app:representation:objective}.

\paragraph{Comparisons and evaluation.}
The base encoder receives only task supervision, while augmentation consistency additionally aligns transformed views.
Geometric controls impose predefined transformation structure through feature pooling, orientation-indexed C8 features, or learned spatial alignment with an STN~\citep{jaderberg2015spatial}.
SupCon~\citep{khosla2020supervised} organizes representations using task labels, while behavior-based contrastive learning additionally uses continuous outcome similarity.
Subspace controls predict invariant directions with separate fixed, ground-truth, or response-estimated geometry heads, testing whether auxiliary geometry prediction alone is sufficient without shaping the encoder differential.
The adapted Structured Flow Autoencoder (SFA)~\citep{xu2026structured} tests whether adding generative training under the same observable supervision improves the learned representation.
Training protocols, information access, and objective details are given in \appref{app:representation:protocol}.
AUROC measures equivalence discrimination, subspace F1 measures agreement of invariant directions, and balanced rank accuracy (RA) measures agreement of their dimensions with equal weighting of the true dimensions $3$, $4$, and $5$.
The latter two metrics are computed from the encoder differential itself.

\begin{wraptable}{r}{0.5\textwidth}
\vspace{-9mm}
\centering
\small
\setlength{\tabcolsep}{3pt}
\resizebox{\linewidth}{!}{%
\begin{tabular}{@{}llccc@{}}
\toprule
Category & Method & AUROC $\uparrow$ & F1 $\uparrow$ & RA (\%) $\uparrow$ \\
\midrule
\textit{Standard} & Base encoder & $0.6283$ & $0.7281$ & $33.87$ \\
& Augmentation consistency & $0.6496$ & $0.8043$ & $44.28$ \\
\midrule
\textit{Geometric} & C4 rotation pooling & $0.6359$ & $0.7526$ & $38.92$ \\
& Eight-angle rotation pooling & $0.6449$ & $0.7816$ & $45.30$ \\
& Rotation--translation pooling & $0.6533$ & $0.7660$ & $41.59$ \\
& C8 rotation features & $0.6746$ & $0.7472$ & $38.50$ \\
& Learned alignment (STN) & $0.6842$ & $0.7256$ & $35.22$ \\
\midrule
\textit{Contrastive} & SupCon & $0.7498$ & $0.8092$ & $51.41$ \\
& Behavior-based contrastive & $0.7216$ & $0.8167$ & $48.39$ \\
\midrule
\textit{Subspace} & Fixed subspace per task & $0.7205$ & $0.8153$ & $48.34$ \\
\textit{supervision} & Ground-truth subspace head & $0.7333$ & $0.8121$ & $48.23$ \\
& Learned subspace head & $0.7146$ & $0.8052$ & $48.07$ \\
\midrule
\textit{Generative} & SFA & $0.7113$ & $0.8082$ & $48.18$ \\
\midrule
& \textbf{\textit{Ours}} & $\mathbf{0.7503}$ & $\mathbf{0.9171}$ & $\mathbf{82.13}$ \\
\bottomrule
\end{tabular}%
}
\caption{\textbf{MNIST Experiment on Task-dependent Local Geometry.}
Values are means over six seeds, and \textbf{bold} denotes the highest mean in each column.}
\label{tab:mnist-results}
\vspace{-5mm}
\end{wraptable}

\paragraph{Results and mechanism.}
Ours achieves the highest means across all three metrics in \tabref{tab:mnist-results}, with substantially stronger geometric recovery.
Despite comparable equivalence AUROC, ours achieves substantially higher rank accuracy than baselines, more often recovering the correct number of independent local directions that preserve the task-relevant outcome.
This distinction shows that recognizing equivalent realizations does not by itself ensure recovery of their local geometry.
The subspace controls also perform substantially worse on geometric recovery, showing that predicting local geometry in a separate head is not sufficient when the encoder differential itself does not reflect that geometry.
Together, these results support a context-dependent local quotient geometry rather than a single global invariance, with transformed views showing the context-dependent distinctions (\figref{fig:mnist-encoder-sensitivity}, \figref{fig:mnist-context-tsne}).
A separate task-conditioned planar study further recovers changes in local rank across workspace regions, testing geometry whose dimension varies with realization (\appref{app:planar-geometry}).
Component ablations are reported in \tabref{tab:mnist-leave-one-out-ablation}.

\subsection{Behavioral equivalence in language}
\label{sec:experiments:language}

We test whether differently phrased questions share a representation when they request the same result.
For example, \emph{Which movies did \{M0\} direct?} and \emph{Which movies were directed by \{M0\}?} are equivalent, whereas replacing \emph{direct} with \emph{edit} changes the requested answer.
We derive executable questions from CFQ~\citep{keysers2020measuring} with controlled paraphrase, negation/quantity variants, and compositions.
A world specifies a synthetic setting of fixed entities and relations, and executing each question across a shared panel of $32$ distinct worlds produces a finite behavior signature used for supervision.
We instantiate our language model with the BERT-base~\citep{devlin2019bert} backbone, whose finite behavior signatures are mapped by \eqnref{eq:app-completion} to a $128$-dimensional quotient representation using text alone at inference.
Full data construction, model, training, and executable evaluation details are given in \appref{app:language}.

\paragraph{Comparisons and evaluation.}
We evaluate two representation pathways.
\emph{Direct text} baselines learn a $128$-dimensional representation directly from BERT features, while \emph{Behavior} baselines first predict the $512$-dimensional finite behavior signature and then encode it.
The autoencoder uses reconstruction, while RNC~\citep{zha2023rank}, weighted contrastive learning, and SupCon organize either pathway using answer-distance ordering, graded answer similarity, and binary equivalence, respectively.
Ours applies the fixed projection and complementary reconstruction of \eqnref{eq:app-completion} to predicted behavior.
All BERT comparisons share answer supervision, sentence streams, output dimension, and $5000$ backbone updates, with validation-only selection.
AUROC measures equivalence discrimination and FPR$_{95}$ measures false merges at $95\%$ recall.
Pairs are labeled equivalent when executable forms specify the same result and distinct when they disagree in at least one world.

\begin{table}[t]
\centering
\setlength{\tabcolsep}{4pt}
\resizebox{0.85\linewidth}{!}{%
\begin{tabular}{@{}lcccccccc@{}}
\toprule
& \multicolumn{2}{c}{Original} & \multicolumn{2}{c}{Paraphrases} & \multicolumn{2}{c}{Negation/quantity} & \multicolumn{2}{c}{Compositions} \\
\cmidrule(lr){2-3}\cmidrule(lr){4-5}\cmidrule(lr){6-7}\cmidrule(lr){8-9}
Representation & AUROC $\uparrow$ & FPR$_{95}$ $\downarrow$ & AUROC $\uparrow$ & FPR$_{95}$ $\downarrow$ & AUROC $\uparrow$ & FPR$_{95}$ $\downarrow$ & AUROC $\uparrow$ & FPR$_{95}$ $\downarrow$ \\
\midrule
Direct text autoencoder
& $0.5356$ & $0.954$ & $0.8148$ & $0.576$ & $0.9212$ & $0.395$ & $0.7077$ & $0.827$ \\
Direct text + RNC
& $0.5288$ & $0.957$ & $0.8053$ & $0.681$ & $0.9264$ & $0.462$ & $0.7229$ & $0.845$ \\
Direct text + weighted contrastive
& $0.9486$ & $0.250$ & $0.9953$ & $0.009$ & $0.9725$ & $0.109$ & $0.9792$ & $0.091$ \\
Direct text + SupCon
& $0.9230$ & $0.270$ & $0.9921$ & $0.021$ & $0.9912$ & $0.038$ & $0.9646$ & $0.178$ \\
Behavior autoencoder
& $0.5895$ & $0.952$ & $0.8399$ & $0.536$ & $0.9366$ & $0.197$ & $0.7679$ & $0.698$ \\
Behavior + RNC
& $0.5422$ & $0.971$ & $0.7968$ & $0.728$ & $0.9188$ & $0.509$ & $0.7093$ & $0.821$ \\
Behavior + weighted contrastive
& $0.9557$ & $0.241$ & $0.9951$ & $0.009$ & $0.9954$ & $0.022$ & $0.9877$ & $0.034$ \\
Behavior + SupCon
& $0.9497$ & $0.147$ & $0.9965$ & $0.011$ & $0.9757$ & $0.073$ & $0.9837$ & $0.057$ \\
\textbf{\textit{Ours}}
& $\mathbf{0.9974}$ & $\mathbf{0.010}$ & $\mathbf{0.9998}$ & $\mathbf{0.000}$ & $\mathbf{0.9997}$ & $\mathbf{0.002}$ & $\mathbf{0.9991}$ & $\mathbf{0.001}$ \\
\bottomrule
\end{tabular}%
}
\caption{\textbf{Language equivalence experiment} on CFQ-derived executable questions.
The four subsets test original questions, single paraphrases, meaning-changing negation or quantity edits, and compositions of rewrites.
}
\label{tab:language-equivalence}
\vspace{-5mm}
\end{table}

\paragraph{Results.}
Ours achieves the highest reported AUROC and lowest FPR$_{95}$ in \tabref{tab:language-equivalence}, including displayed ties.
Low FPR$_{95}$ shows that equivalent wording can share a representation while distinctions in the requested result are retained.
Under most objectives, behavior-based representations improve average AUROC and FPR$_{95}$ over direct text, supporting the use of predicted behavior.
These results support learning shared coordinates from answer behavior without requiring transformations between equivalent questions, extending the quotient representation to a non-geometric domain.

\subsection{Flow Matching on Quotient Fiber}
\label{sec:experiments:planar}

With $z^\star$ fixed, we generate different joint configurations that reach the same target while following the cost-sensitive fiber distribution.
This experiment separates two requirements of quotient-based generation, preserving the selected equivalence class and learning the distribution over alternative representatives within that class.
We experiment in both 2D and 3D space, with 3 and 4 joint planar arms in 2D retaining endpoint position, with obstacles in the 3 joint setting, and the seven-DoF Franka Emika Panda manipulator in 3D retaining both position and orientation, using PyBullet for simulating collision.
Analytic kinematics independently evaluate physical accuracy, separating preservation of the learned equivalence class from agreement with the true outcome.
On 6,000 held-out Panda configurations across three seeds, the learned pose-map Jacobian maintains numerical rank six, with a minimum sixth singular value of $3.60\times10^{-4}$ above the $10^{-7}$ threshold.

\begin{table}[b]
\vspace{-4mm}
\centering
\begin{minipage}[t]{0.59\textwidth}
\vspace{0pt}
\centering
\resizebox{\linewidth}{!}{%
\begin{tabular}{lcccccc}
\toprule
& \multicolumn{2}{c}{3 Joint}
& \multicolumn{2}{c}{3 Joint+obs.}
& \multicolumn{2}{c}{4 Joint}\\
\cmidrule(lr){2-3}\cmidrule(lr){4-5}\cmidrule(lr){6-7}
Method
& SR (\%) $\uparrow$ & SW$_1$ $\downarrow$
& SR (\%) $\uparrow$ & SW$_1$ $\downarrow$
& SR (\%) $\uparrow$ & SW$_1$ $\downarrow$\\
\midrule
Conditional FM
& $0.079$ & $0.0366$
& $0.068$ & $0.0661$
& $0.066$ & $0.0294$\\
RFM
& $0.123$ & $0.0341$
& $0.111$ & $0.0697$
& $0.108$ & $0.0288$\\
\midrule
FM + final proj.
& $99.988$ & $0.0325$
& $90.383$ & $0.0617$
& $75.683$ & $0.0275$\\
PCFM
& $\mathbf{99.997}$ & $0.2506$
& $92.085$ & $0.2293$
& $\mathbf{75.977}$ & $0.2561$\\
RFM + final proj.
& $99.986$ & $0.0319$
& $89.380$ & $0.0665$
& $75.545$ & $0.0277$\\
\midrule
\textit{\textbf{Ours}}
& $99.992$ & $\mathbf{0.0232}$
& $\mathbf{97.085}$ & $\mathbf{0.0328}$
& $75.128$ & $\mathbf{0.0267}$\\
\bottomrule
\end{tabular}%
}
\caption{\textbf{Planar-arm fixed-target generation results.}
SR measures physical endpoint success, while SW$_1$ measures joint-distribution error.}
\label{tab:planar-comparisons}
\end{minipage}%
\hfill
\begin{minipage}[t]{0.40\textwidth}
\vspace{0pt}
\centering
\resizebox{\linewidth}{!}{%
\begin{tabular}{lccc}
\toprule
Method
& Pose SR (\%) $\uparrow$
& SW$_1$ $\downarrow$
& Comp. TV $\downarrow$\\
\midrule
Conditional FM
& $0.000$ & --- & ---\\
RFM
& $0.000$ & --- & ---\\
\midrule
FM + final proj.
& $\mathbf{95.788}$ & $0.1199$ & $0.2545$\\
PCFM
& $93.252$ & $0.1613$ & $0.3478$\\
RFM + final proj.
& $95.165$ & $0.1057$ & $0.2318$\\
\midrule
\textit{\textbf{Ours}}
& $95.180$ & $\mathbf{0.0211}$ & $\mathbf{0.0467}$\\
\bottomrule
\end{tabular}%
}
\caption{\textbf{Spatial-arm fixed-target generation results.}
Pose SR counts missing outputs as failures.
Distribution errors use accepted configurations, with --- indicating no accepted outputs.
}
\label{tab:spatial-main-results}
\end{minipage}
\end{table}

\paragraph{Comparisons and evaluation.}
Conditional flow matching (FM)~\citep{lipman2023flow} generates directly in joint space, while Riemannian Flow Matching (RFM)~\citep{chen2024riemannian} uses geodesic conditional paths on the flat torus, implemented by shortest wrapped interpolation in periodic joint-angle space.
FM and RFM with final projection numerically correct generated configurations toward $q(x)=z^\star$ after sampling, while Physics-Constrained Flow Matching (PCFM)~\citep{utkarsh2025physics} applies corrections throughout sampling.
All methods use the same target distribution, and all numerical corrections use the same frozen quotient map $q$ and its Jacobian.
This controlled comparison holds the learned equivalence constraint and target distribution fixed, isolating the generation mechanism rather than differences in learning $q$.
It tests whether the fiber-preserving decoder enables more accurate modeling of the representative distribution than ambient-space generation or numerical constraint correction alone.
Source distributions and model inputs follow each method, with implementation details in \appref{app:planar-comparisons} and \appref{app:spatial}.

We evaluate $2{,}048$ configurations per condition over three seeds, using $64$ planar targets and $128$ Panda target and scene requests.
Planar success rate (SR) requires physical endpoint accuracy, feasibility, and numerical validity.
Panda pose SR counts physically accurate poses over the requested samples.
SW$_1$ measures joint-distribution error, while component total variation (TV) on Panda measures probability error across disconnected solution families.
Acceptance checks, missing-output accounting, and evaluation tolerances are given in \appref{app:spatial}.
A matched study further validates the horizontal correction in \eqnref{eq:method-decoder}, showing substantially lower Panda physical position error under implicit decoding than under linear tangent displacement (\appref{app:spatial-charts}, \figref{fig:spatial-chart-displacement}).

\paragraph{Results.}
Without numerical correction, FM and RFM rarely preserve the selected target (\tabref{tab:planar-comparisons}).
Projection-based methods recover high SR, showing that explicit constraint enforcement can recover valid target-equivalent configurations, but their representative distributions remain substantially different.
Ours achieves the lowest SW$_1$ in all three planar settings and the highest SR with obstacles.
PCFM attains the highest SR for 3 and 4 joints, but with substantially larger SW$_1$, giving a clear separation between target satisfaction and distribution matching.
Under the same learned equivalence constraint, these results support more accurate matching of the cost-sensitive representative distribution while maintaining near-best SR.

On Panda, uncorrected FM and RFM produce no successful outputs (\tabref{tab:spatial-main-results}).
Among corrected methods, ours achieves pose SR comparable to RFM with final projection and slightly below FM with final projection, while reducing both SW$_1$ and component TV by about $80\%$ relative to the strongest distribution-matching baseline.
SW$_1$ measures the overall joint distribution, while component TV measures probability allocation across disconnected solution families.
Their joint improvement shows that the gain is not higher pose accuracy, but more accurate probability assignment both within and across equivalent solution families.

\subsection{Flow Matching with Quotient Motion}
\label{sec:experiments:dynamics}

\subsubsection{Spatial-arm motion}
\label{sec:experiments:arm-motion}

We evaluate \eqnref{eq:method-moving-flow} on prescribed position and pose (position + orientation) paths for the Panda arm, testing flow matching with changing quotient coordinates on four- and one-dimensional regular fibers, respectively.
We consider hold, straight, curved, and loop movement tasks.

\begin{wraptable}{r}{0.4\linewidth}
\vspace{-6.5mm}
\centering
\setlength{\tabcolsep}{3pt}
\resizebox{\linewidth}{!}{%
\begin{tabular}{lcccc}
\toprule
& \multicolumn{2}{c}{Position tracking} & \multicolumn{2}{c}{Pose tracking}\\
\cmidrule(lr){2-3}\cmidrule(lr){4-5}
Method & SR (\%) $\uparrow$ & SW$_1$ $\downarrow$
& SR (\%) $\uparrow$ & SW$_1$ $\downarrow$\\
\midrule
Ambient FM & $2.08$ & $0.01438$ & $11.46$ & $0.01728$\\
FM + step retract. & $95.83$ & $0.01401$ & $94.79$ & $0.01639$\\
Constrained FM & $95.83$ & $0.01400$ & $94.79$ & $0.01633$\\
RFM (adapted) & $88.54$ & $\mathbf{0.01045}$ & $90.63$ & $0.00319$\\
\midrule
\textit{Ours} & $\mathbf{98.96}$ & $0.01139$
& $\mathbf{97.92}$ & $\mathbf{0.00254}$\\
\bottomrule
\end{tabular}%
}
\caption{\textbf{Flow Matching with Quotient Motion.}
Three-seed means of SR and SW$_1$.
}
\label{tab:spatial-dynamic-flow-main}
\vspace{-4.5mm}
\end{wraptable}

\paragraph{Comparisons and evaluation.}
Ambient FM predicts joint-space velocities directly, FM + step retraction corrects intermediate states onto the moving constraint, and Constrained FM uses the projectable parameterization in \eqnref{eq:method-velocity}.
Ours applies flow matching in the moving decoder coordinates.
Unlike RFM in the fixed-target comparison, adapted RFM~\citep{chen2024riemannian} here uses our local geometry and the same moving implicit decoder.
Both therefore follow the prescribed quotient path through the same decoder, but differ in how they learn motion among equivalent configurations.
Ours learns from linear interpolation in the decoder coordinates, whereas adapted RFM constructs training paths using the induced metric of the initial fiber, with arc-length interpolation for pose and coordinate distance rather than geodesic distance for position.
The metric remains fixed in time, while the decoder follows the prescribed quotient path.
All methods share the frozen learned outcome map, path requests, initial representatives, target distribution, and local geometry.
SR measures successful simulated execution under a shared controller, and SW$_1$ measures terminal joint-distribution error over completed numerical rollouts.
Success requires $5$\,mm position accuracy and, for pose, $1^\circ$ orientation accuracy, with completion and execution protocols given in \appref{app:spatial-dynamic-flow}.

\paragraph{Results and mechanism.}
Ours achieves the highest reported SR for both position and pose motion and the lowest SW$_1$ for pose (\tabref{tab:spatial-dynamic-flow-main}).
FM + step retract. and constrained FM approach our SR but have higher SW$_1$, especially for pose.
Adapted RFM gives closer SW$_1$ and lower position SW$_1$, but substantially lower SR on both tasks.
Since RFM also uses the moving decoder, these differences concern learned transport and execution within shared local geometry, rather than whether the prescribed quotient motion is included.
Its lower position SW$_1$ is conditional on completed rollouts and should therefore be read alongside execution success.
The no-transport ablation retains the moving decoder while fixing the local coordinate and substantially worsens SW$_1$ (\appref{app:spatial-dynamic-flow}), isolating the benefit of learned coordinate transport from preservation of the prescribed quotient path.
A planar diagnostic verifies projectability, with equivalent configurations inducing the same quotient trajectory up to numerical error (\appref{app:planar-dynamics}).

\subsubsection{MNIST generation within and across fibers}
\label{sec:experiments:mnist-generation}

\begin{wrapfigure}{r}{0.3\textwidth}
\vspace{-5mm}
\centering
\includegraphics[width=\linewidth]{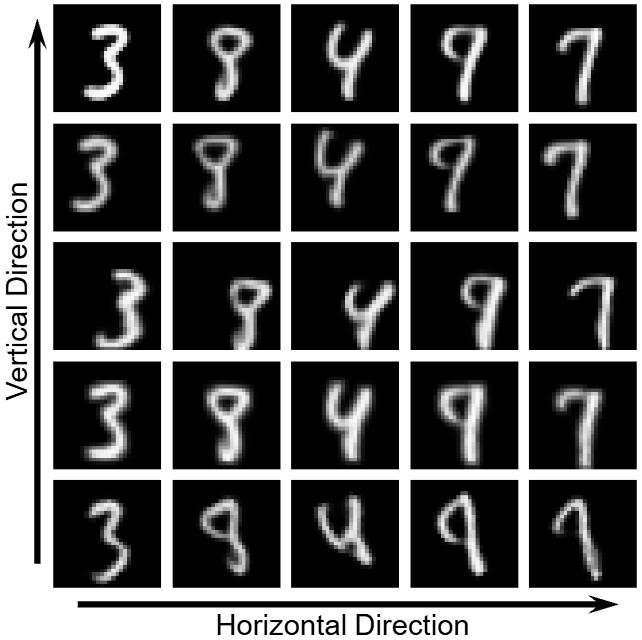}
\caption{\textbf{MNIST Generation within and across Fibers.} Rows are within-fiber samples, all moved along one learned quotient trajectory from 3 $\rightarrow$ 4 $\rightarrow$ 7. Midpoint columns are intermediate quotient states.}
\label{fig:mnist-generation}
\vspace{-4mm}
\end{wrapfigure}

We next apply the generation constructions of \secref{sec:experiments:planar} and \secref{sec:experiments:arm-motion} to images, using the encoder of \secref{sec:experiments:representation} under the identity context.
The encoder is kept frozen, and the generators are trained afterward.
Images are represented in invertible whitened logit coordinates, which induce a fixed empirical metric that reflects the variation in training images (\appref{app:mnist-generation}).
Within a fiber, we initialize candidate vertical directions from the renderer transformations used to train the encoder and project them onto the null space of the encoder Jacobian.
As in the arm experiments, the fiber-preserving decoder in \eqnref{eq:method-decoder} corrects each displacement so that the quotient coordinate is preserved.
Flow matching in the decoder coordinates then learns how samples are distributed along these corrected directions.
Across fibers, a flow learned in quotient coordinates is lifted to image space through the horizontal lift in \eqnref{eq:method-projectors}.
Since the lift realizes a shared quotient velocity, equivalent images follow the same quotient trajectory.

In \figref{fig:mnist-generation}, each column lies on a single fiber of the identity context.
Since this context retains only digit identity, rotation, translation, slant, and thickness are all behavior-preserving, and a fiber admits any combination of these variations as long as the digit itself is unchanged.
Each row then follows one learned quotient trajectory from 3 $\rightarrow$ 4 $\rightarrow$ 7, so images that start on the same fiber remain on a shared fiber at every step.
The learned quotient geometry therefore organizes images by what they represent rather than how they are drawn, with vertical motion changing appearance and horizontal motion changing identity.

\vspace{-2mm}
\section{Conclusion}
\label{sec:conclusion}

We introduced a framework that learns equivalence from task-relevant outcomes without prescribing a group action.
Its quotient representation identifies shared behavior, and in continuous domains, its differential defines local quotient geometry.
Image and language experiments support equivalence recognition and task-dependent geometric recovery, while robot experiments demonstrate the complementary roles of finite fiber preservation and probability assignment.
Generation with a frozen MNIST encoder further illustrates motion within and across learned fibers in image space.
Moving-target experiments extend this construction to alternative trajectories that realize a shared evolving outcome.
Together, these contributions enable a model to separate what outcome must be preserved from which realization should be used to achieve it. We plan to extend this framework to real-world manipulation, tasks spanning longer horizons, and world models that operate in learned quotient spaces.
\subsection*{AI use statement}

We received assistance from AI in executing baseline experiments, debugging code, constructing synthetic language augmentations, retrieving relevant literature, and suggesting minor wording and grammar corrections.
For baseline experiments, LLM agents assisted with implementing and setting up baseline methods from their original descriptions and adapting them to our experimental settings.
The core implementation of our proposed method and the overall experimental codebase were developed by the authors, with LLM assistance used for debugging, identifying implementation issues, and suggesting code corrections.
The language augmentations use controlled rewrites of CFQ-derived questions, including active/passive voice, conjunction order, wording changes, and their compositions, together with variants that change negation or quantity (Appendix~\ref{app:language}).  
We take responsibility for reviewing all AI-assisted material, verifying references and research claims, and checking generated data and experimental artifacts. 
We take responsibility for the final content of this work, including text, claims, and artifacts produced with the aid of generative AI.

\subsection*{Ethics statement}

This work uses MNIST images, controlled CFQ-derived executable questions, and simulated robot arms, with no human-subject recruitment or physical-robot deployment.
The main risk is that an inaccurate behavior definition or learned quotient map may collapse distinctions that matter outside the evaluated task.
Accordingly, language equivalence and robotic accuracy are evaluated independently of the learned representation where possible.
The reported results do not constitute guarantees of unrestricted semantic equivalence, real-world safety, or deployment reliability.

\subsection*{Reproducibility statement}

Section~\ref{sec:methods} defines the quotient representation, local geometry, implicit decoder, target distribution, and flow-matching constructions.
\appref{app:proofs} provides the supporting derivations, proofs, and assumptions.
\appref{app:representation} and \appref{app:language} describe data construction, splits, model architectures, training objectives, and evaluation protocols for the MNIST and language experiments, including MNIST generation within and across fibers (\appref{app:mnist-generation}).
\appref{app:planar} and \appref{app:spatial} specify the arm systems, learned geometry, local decoder construction, training targets, comparison methods, and metrics.
\appref{app:spatial-dynamic-flow} details moving-target flow matching and simulated execution.
These sections also specify model selection, seed counts, and the treatment of numerical failures, rejected samples, and incomplete trajectories.

\subsubsection*{Acknowledgments}
This work was supported by the National Research Foundation of Korea(NRF) grant funded by the Korea government(MSIT) (No. RS-2023-00241758).
M. Ghaffari was supported by AFOSR YIP FA9550-25-1-0224.

\bibliography{iclr2027_conference}
\bibliographystyle{iclr2027_conference}

\clearpage
\appendix
\numberwithin{equation}{section}
\section{Related work}
\label{app:related}

\paragraph{Equivalence, invariance, and representations.}
Data augmentation encourages consistency under selected transformations~\citep{chen2020group}, while group-equivariant architectures build a known transformation action into the model~\citep{cohen2016group,weiler2019general,maron2019invariant,satorras2021n,finzi2021emlp}.
Canonicalization learns representatives while retaining an underlying transformation group~\citep{kaba2023canonicalization}.
IQVAE similarly assumes a specified symmetry group and combines group-invariant encoding, quotient reconstruction, and a Riemannian isometry objective~\citep{huh2023isometric}.
Our equivalence is instead defined from task-relevant behavior, without requiring an explicit transformation between equivalent realizations.
In smooth realization spaces, regular level sets of the learned quotient map provide the corresponding local geometry, with group-based quotients recovered as a special case.

\paragraph{Local differential constraints.}
Tangent propagation constrains network derivatives along selected infinitesimal transformations~\citep{simard1991tangent}.
Our image objectives also use derivatives to identify behavior-preserving directions, but these directions arise as kernels of a single learned quotient map.
On constant-rank regions, they therefore form an integrable distribution tangent to its fibers, while independently predicted projectors do not necessarily define coherent equivalence manifolds (\appref{app:geometry-proofs}).

\paragraph{Flow matching on manifolds and quotients.}
Flow matching and rectified flow learn deterministic probability transport through time-dependent velocity fields~\citep{lipman2023flow,liu2023rectified}.
Riemannian Flow Matching extends this construction to supplied manifold geometries~\citep{chen2024riemannian}, while stochastic interpolants connect deterministic and stochastic transport between distributions~\citep{albergo2025stochastic}.
Our use of flow matching follows these transport objectives after expressing the target distribution in local decoder coordinates.
The distinction lies in learning the quotient geometry, constructing a fiber-preserving decoder, and defining the cost-sensitive target distribution.

QSDM constructs quotient diffusion from an isometric group action and horizontally lifts the quotient dynamics~\citep{xu2026quotient}.
Its horizontal construction removes the need to predict vertical components associated with the group action.
Our setting instead learns equivalence from task-relevant behavior and retains within-fiber variation because equivalent realizations can differ in feasibility or physical cost.
Projectability requires equivalent representatives to induce the same quotient velocity while allowing different motions within the fiber.
Group-equivariant dynamics are recovered under the assumptions of Cor.~\ref{cor:group}.

\paragraph{Control and reinforcement learning.}
Bisimulation uses reward and transition behavior to identify task-relevant similarity between states~\citep{ferns2004metrics,zhang2021bisimulation,kemertas2021robust,zang2023bisimulation}.
Our equivalence is instead defined directly from task-relevant behavior under the fixed context of each experiment.
Equivariant Q-learning assumes known transformations of observations and actions and imposes the corresponding equivariance~\citep{wang2022equivariant}.
Diffusion and flow policies model multimodal robot actions or trajectories~\citep{chi2023diffusion,ke2024diffuser,gkanatsios2025flowmatch}, while our arm experiments study generation and dynamics under a selected target or quotient path using a frozen learned quotient map.

\paragraph{Attribution of the mathematical ingredients.}
The quotient and regular-fiber arguments use standard differential topology~\citep{lee2012smooth}, while the vertical-horizontal decomposition uses Riemannian geometry~\citep{lee2018riemannian}.
The implicit decoder uses the implicit function theorem, and the language construction uses standard linear algebra.
The target distribution uses the coarea and area formulas~\citep{federer1969geometric}, while flow matching follows existing deterministic transport objectives~\citep{lipman2023flow,chen2024riemannian}.
\section{Supporting derivations and proofs}
\label{app:proofs}
\subsection{Behavior and coherent representation}
\label{app:behavior}

\paragraph{Behavior and finite evidence.}
Equality of any specified map $B_c$ defines an equivalence relation.
For images, $B_c$ retains identity and context-selected transformation quantities, while for arms it is the endpoint or pose.
For language, $B_c(x)$ denotes the executable behavior of question $x$, equivalently its answer function over admissible worlds.
Given a finite panel $\mathcal W=\{w_1,\ldots,w_L\}$, we observe the finite signature
\begin{equation}
    B_c^{\mathcal W}(x)
    =
    \bigl(
    \phi_{\rm ans}(\operatorname{answer}(x,w_\ell))
    \bigr)_{\ell=1}^{L}.
    \label{eq:app-language-observed-behavior}
\end{equation}
\label{app:language-formulation}
Equality of $B_c$ implies equality of $B_c^{\mathcal W}$, but agreement on a finite panel does not establish executable equivalence.
Accordingly, language positives require executable equivalence certificates, negatives require an observed answer disagreement, and unresolved pairs remain unresolved (\appref{app:language}).
The image and arm protocols specify their observed outcomes in \appref{app:representation} and \appref{app:planar-geometry}.

\paragraph{Projection and complementary reconstruction.}
\label{app:completion}
In the language setting, the model predicts the finite observed behavior $\widehat B^{\mathcal W}(x)$ and projects it to a lower-dimensional quotient coordinate.
A complementary reconstruction models the remaining behavior information without altering this coordinate.

For full-row-rank $C\in\mathbb R^{d_q\times m}$, let
$C^\dagger=C^\top(CC^\top)^{-1}$.
We define
\begin{equation}
        q(x)
    =
    C\bigl(\widehat B^{\mathcal W}(x)-b\bigr),
    \qquad
    \psi(z)
    =
    b+C^\dagger z+(I-C^\dagger C)h_\psi(z),
    \qquad
    \widetilde B^{\mathcal W}=\psi\circ q.
    \label{eq:app-completion}
\end{equation}
Here $\widehat B^{\mathcal W}(x)$ is the predicted finite behavior signature, $b$ centers its representation, and $C$ selects the $d_q$ coordinates retained by the quotient.
The term $C^\dagger z$ maps the retained coordinates back to behavior space, while
$(I-C^\dagger C)h_\psi(z)$ models complementary behavior components predictable from $z$ without changing the quotient coordinate.
The language instantiation uses orthonormal rows of $C$, giving $C^\dagger=C^\top$, with the construction of $C$ and $b$ detailed in \appref{app:language}.

This separation makes the role of the quotient coordinate explicit.
Since
$CC^\dagger=I_{d_q}$
and
$C(I-C^\dagger C)=0$,
\begin{equation}
    C(\psi(z)-b)=z.
    \label{eq:app-completion-consistency}
\end{equation}
Thus, reconstruction through the complementary component cannot modify the retained quotient coordinate.
When differentiable,
$CD\psi_z=I_{d_q}$,
so both $\psi$ and $D\psi_z$ are injective.
Consequently,
$q(x)=q(x')$ if and only if
$\widetilde B(x)=\widetilde B(x')$,
and
$\ker D\widetilde B_x=\ker Dq_x$.
The completion therefore preserves both equality of the modeled quotient coordinates and their local null directions.

These identities establish consistency between the quotient coordinate and its complementary reconstruction.
Agreement with the observed finite behavior also depends on behavior-prediction and reconstruction error.
If
$\|B^{\mathcal W}-\widehat B^{\mathcal W}\|\le\varepsilon_B$
and
$\|\widehat B^{\mathcal W}-\widetilde B^{\mathcal W}\|\le\varepsilon_R$
on the compared support, and $\psi$ is $L_\psi$-Lipschitz, then
\begin{equation}
    \|B^{\mathcal W}(x)-B^{\mathcal W}(x')\|
    \le
    2(\varepsilon_B+\varepsilon_R)
    +
    L_\psi\|q(x)-q(x')\|.
    \label{eq:app-behavior-error}
\end{equation}
Thus quotient-coordinate agreement controls agreement of the finite observed behavior only up to prediction and reconstruction error.
Executable equivalence remains defined by $B_c$, rather than finite-panel agreement in $B_c^{\mathcal W}$.

\subsection{Local geometry and representation conditions}
\label{app:geometry-proofs}

\paragraph{Regular fibers.}
The map $[x]_q\mapsto q(x)$ identifies the quotient set with $q(\mathcal M)$.
For a $C^2$ submersion $q:\mathcal M^k\to\mathcal Z\subset\mathbb R^r$, local coordinates $(z,u)$ satisfy $q(z,u)=z$ by the submersion theorem~\citep{lee2012smooth}.
Therefore $\dim\mathcal F_z=k-r$ and $T_x\mathcal F_z=\ker Dq_x$.
For redundant outcome coordinates, use local coordinates on the constant-rank image.
Under the local regularity assumption in \secref{sec:methods:geometry}, this construction does not establish smooth continuation across rank-changing boundaries or a single chart covering disconnected components.

\paragraph{Integrability.}
\label{app:integrability}
For vertical $C^1$ fields $a,b$, $aq^j=bq^j=0$, so $[a,b]q^j=0$ and $Dq[a,b]=0$.
The local level sets above are integral manifolds of this distribution.
By contrast, $\operatorname{span}\{\partial_{x_1},\partial_{x_2}+x_1\partial_{x_3}\}$ has a smooth rank-two projector but bracket $\partial_{x_3}$ outside its span.
Thus independent pointwise projectors need not define equivalence surfaces.
A connected integral manifold need not exhaust a disconnected level set.

\paragraph{Metric projectors and the horizontal lift.}
\label{app:projectors}
For an $M_x$-orthonormal supported frame $S_x$, write $A=Dq_xS_x$ with full row rank.
In support coordinates,
$\Pi^H=A^\top(AA^\top)^{-1}A$ and $\Pi^V=I-\Pi^H$ are complementary orthogonal projectors, with $A\Pi^V=0$.
Transporting through $S_x$ gives \eqnref{eq:method-projectors}, including $Dq_xL_x=I_r$ and $Dq_xP_x^V=0$.
Every supported solution to $Dq_xv=b$ is
$v=S_x(A^\top(AA^\top)^{-1}b+\eta)$, $\eta\in\ker A$.
The two terms are orthogonal, proving that $L_xb$ is the unique minimum-$M_x$-norm lift.
Likewise, for a supported prediction $f$,
\begin{equation}
 \arg\min_{Dq_xv=b}\tfrac12\|v-f\|_{M_x}^2
 =f+L_x(b-Dq_xf)=L_xb+P_x^Vf.
 \label{eq:app-planar-qp}
\end{equation}
Thus equality-constrained velocity projection and the projectable parameterization coincide under these assumptions.

\paragraph{Numerical rank.}
Surjectivity requires $\sigmaSur(A)=\sqrt{\lambda_{\min}(AA^\top)}>0$ on the used region.
A small singular value or a finite secant is not an exact null direction.
With damping, $DqL_\lambda=I-\lambda(AA^\top+\lambda I)^{-1}$, so the right-inverse identity is only approximate.
This differs from damped iterations that converge to an exact nonlinear constraint root.

\paragraph{When an encoder represents the quotient.}
\label{app:representation-proof}
For differentiable $E$, if $DE_xP_x^V=0$ and $DE_x|_{\mathcal H_x}$ is injective, then $\ker DE_x=\mathcal V_x$.
Indeed, decompose $v=v_V+v_H$; $DE_xv=0$ forces $v_H=0$.
In submersion coordinates, $\partial_uE=0$ then gives $E(z,u)=\bar E(z)$ locally.
Global factorization additionally requires constancy across all pieces of each fiber, and class separation requires injectivity of $\bar E$.
For a horizontal orthonormal frame $H_x$, the needed injectivity is
\begin{equation}
 \sigmaInj(DE_xH_x)=\inf_{\|h\|=1}\|DE_xH_xh\|>0.
 \label{eq:app-injectivity}
\end{equation}
The horizontal objective in \eqnref{eq:app:recorded-image-jacobian-losses} uses each of these directions.
For a unit-normalized $p$-dimensional encoding, the derivative has image in a $(p-1)$-dimensional tangent space, requiring $r\le p-1$.
The MNIST losses encourage these properties but do not make them exact architectural identities.

\subsection{Implicit decoding and numerical conditions}
\label{app:decoder-proof}

Let $\Psi_i$ be an injective $C^2$ support chart around an anchor $x_i$ with $q(x_i)=z^\star$.
Choose orthonormal vertical and horizontal coordinate frames $E_i^V,E_i^H$ at the anchor and define
\begin{equation}
 F_i(h,\xi)=q\!\left(\Psi_i(E_i^V\xi+E_i^Hh)\right)-z^\star.
 \label{eq:method-implicit-function}
\end{equation}
Under the nonsingularity condition introduced in \secref{sec:methods:decoder}, the implicit function theorem gives the unique local $C^2$ correction $h_i(\xi)$ through the anchor.
Choose $R_i$ so that the closed vertical ball lies inside this valid graph neighborhood and set
\begin{equation}
 \varrho_i(u)=R_i u(1+\|u\|^2)^{-1/2},\qquad
 \varphi_i(u)=\Psi_i(E_i^V\varrho_i(u)+E_i^Hh_i(\varrho_i(u))).
 \label{eq:method-radial}
\end{equation}

\begin{theorem}[Fiber-preserving decoding]
\label{thm:decoder}
On the specified valid branch, every decoded coordinate trajectory $X_t=\varphi_i(U_t)$ satisfies $q(X_t)=z^\star$.
\end{theorem}
\begin{proof}
The correction satisfies $F_i(h_i(\xi),\xi)=0$, and $\varrho_i$ maps $\mathbb R^{d_i}$ into its valid vertical ball.
Substitution proves the claim.
For $K_H=Dq\,D\Psi_iE_i^H$ and $K_V=Dq\,D\Psi_iE_i^V$, differentiation gives $Dh_i=-K_H^{-1}K_V$, hence
\begin{equation}
 D\varphi_i=D\Psi_i(E_i^V-E_i^HK_H^{-1}K_V)D\varrho_i,
 \qquad Dq_{\varphi_i(u)}D\varphi_i(u)=0.
 \label{eq:app-decoder-jacobian}
\end{equation}
All differentials here are evaluated at the current graph point.
\end{proof}

The radial map is a diffeomorphism onto the open ball, with
$\varrho_i^{-1}(\xi)=\xi/\sqrt{R_i^2-\|\xi\|^2}$ and
$\det D\varrho_i=R_i^{d_i}(1+\|u\|^2)^{-(d_i+2)/2}>0$.
The graph is an injective immersion because projection onto $E_i^V$ recovers $\xi$; therefore so is $\varphi_i$, and its pullback metric is positive definite.
This justifies its chart-volume factor.

\paragraph{Numerical solver limitations.}
Small residual and full rank do not by themselves identify the intended local branch.
For example, $e^v\sin h=0$ admits both $h=0$ and $h=\pi$.
The experiments therefore use finite branch, residual, and support checks and report failures, coverage, and true outcome accuracy separately.
The identities above apply to the exact implicit branch.
For approximate solves, a small residual alone does not control derivative error.
The volume factor must correspond to the decoder being evaluated.
Orthogonal changes of the vertical frame preserve the physical decoder when its coordinates and graph are transformed consistently.
A decoder mixture retains its local label and does not require a single vector field on overlaps.

\subsection{Conditional measures and chart probabilities}
\label{app:coarea-proof}

\paragraph{Conditioning on a regular fiber.}
Fix a regular submersion $q$ and a reference density $p_{\rm ref}$ relative to the declared support volume.
For this derivation, the explicit feasibility restriction in \eqnref{eq:method-gibbs} is absorbed into $p_{\rm ref}$ by restriction and normalization, assuming positive feasible reference mass.
In local coordinates $\Gamma(z,u)$ with $q(\Gamma(z,u))=z$, write the support metric as
$G=\left(\begin{smallmatrix}G_{zz}&G_{zu}\\G_{uz}&G_{uu}\end{smallmatrix}\right)$.
Then $J_q^2=\det((G^{-1})_{zz})=\det G_{uu}/\det G$.
The coordinate volume formula and a partition of unity give coarea~\citep{federer1969geometric}:
\begin{equation}
 \int f(x)J_q(x)\,\ddvol_{\mathcal M}(x)
 =\int_{\mathcal Z}\int_{\mathcal F_z}f(x)\,\ddvol_{\mathcal F_z}(x)\,\dd z.
 \label{eq:app:coarea}
\end{equation}
Applying it to $fp_{\rm ref}/J_q$ gives the conditional reference density proportional to $p_{\rm ref}/J_q$ on the fiber.
At a requested regular value we use this coarea-defined version, assuming a finite positive normalizer; disintegration alone defines conditionals only almost everywhere.
Cost tilting by $e^{-\beta\mathcal C}$ gives \eqnref{eq:method-gibbs}.
For $\tau=1/\beta>0$, its Gibbs optimality follows from
\begin{equation}
 \mathbb E_P\mathcal C+\tau\operatorname{KL}(P\|\mu_{\rm ref}(\cdot\mid z))
 =\tau\operatorname{KL}(P\|P_z^\star)
 -\tau\log\mathbb E_{\mu_{\rm ref}(\cdot\mid z)}e^{-\mathcal C/\tau}.
 \label{eq:app:gibbs-identity}
\end{equation}
Nonnegativity of KL proves uniqueness when the displayed objective is finite.
The case $\beta=0$ retains the conditional reference.
This is a fiberwise preference law, not a trajectory-optimality claim.

\paragraph{Chart mixture.}
\label{app:chart-proof}
Let $\{\varphi_i\}$ be a finite cover of the target support by valid injective charts, and let $\alpha_i\ge0$ form a partition of unity subordinate to their images.
With $j_i=\sqrt{\det(D\varphi_i^\top M D\varphi_i)}$, define
\begin{equation}
 \begin{gathered}
 b_i(u)=\frac{\alpha_i(\varphi_i(u))p_{\rm ref}(\varphi_i(u))
 e^{-\beta\mathcal C(\varphi_i(u))}j_i(u)}{J_q(\varphi_i(u))},
 \qquad Z_i=\int b_i(u)\,\dd u,\\
 \lambda_i=\frac{Z_i}{\sum_jZ_j},\qquad p_{1,i}=\frac{b_i}{Z_i}.
 \end{gathered}
 \label{eq:method-chart-masses}
\end{equation}
Omit zero-mass charts.
For any integrable $f$, the area formula gives
\[
 \sum_i\lambda_i\int f(\varphi_i(u))p_{1,i}(u)\,\dd u
 =\int_{\mathcal F_z}f(x)p_z^\star(x)\sum_i\alpha_i(x)\,\ddvol_{\mathcal F_z}(x)
 =\mathbb E_{P_z^\star}f .
\]
Thus $1/J_q$ conditions support volume, $j_i$ converts fiber volume to coordinate volume, and $\alpha_i$ removes overlap multiplicity.
Charts may cover different components, but chart identity is not a component label.
Correct within-chart laws alone do not ensure correct component masses.
Missing components remain a support limitation; an incomplete cover recovers only its covered target.
For $d_i=0$, use counting measure and a discrete chart law.

\paragraph{Importance sampling and rejection.}
\label{app:importance}
For known joint proposal $\lambda_i^{\rm prop}r_i(u)>0$ on target support, assign a raw draw weight
$W(i,u)=b_i(u)/(\lambda_i^{\rm prop}r_i(u))$.
Cancellation under proposal expectation gives the target integral above.
With independent draws and finite positive expected weight, the strong law gives consistency of normalized masses and weighted integrals.
The same argument applies chartwise to independent stratified proposals.
Rejected raw draws must keep zero weight; equal accepted counts do not estimate the same masses.

A subsequent physical acceptance function $a(x)$ changes the law to
\begin{equation}
 P_z^a(\dd x)=\frac{a(x)}{\mathbb E_{P_z^\star}a}\,P_z^\star(\dd x).
 \label{eq:app:screening}
\end{equation}
It preserves the normalized target iff $a$ is positive and constant almost surely.
A deterministic gate therefore preserves it only when acceptance is almost sure.
No reweighting recovers a region with zero acceptance.
A zero-total-weight bank is undefined and must be reported as insufficient support.
Bounded rejection, shortages, and any best-of-$K$ selection are consequently part of the evaluation protocol.

\subsection{Conditional flow matching}
\label{app:flow-proof}

\paragraph{Training target.}
\label{app:finite-bank-target}
Let stored chart coordinates $u_{in}$ have normalized weights $w_{in}$.
The planar target is
\begin{equation}
 p_{1,i}^\varepsilon(u)=\sum_n w_{in}\mathcal N(u\mid u_{in},\varepsilon^2I_{d_i}),
 \qquad \varepsilon=0.03.
 \label{eq:method-smoothed-target}
\end{equation}
It approximates the ideal law in \eqnref{eq:method-chart-masses}.
Independent $U_0\sim\mathcal N(0,I_{d_i})$, $U_1\sim p_{1,i}^\varepsilon$, and uniform $t$ define $U_t=(1-t)U_0+tU_1$.
\label{app:flow-training}
Training minimizes
\begin{equation}
 \mathcal L_{\rm FM}
 =\mathbb E\!\left[\|v_{\theta,i}(U_t,t,\zeta_i)-(U_1-U_0)\|^2/d_i\right],
 \qquad d_i>0,
 \label{eq:method-fm}
\end{equation}
with the map and banks frozen; a separate chart head fits their normalized masses.
The spatial implementation instead uses source standard deviation $0.5$ and an atomic weighted target (\appref{app:spatial}).
The following smooth-endpoint result requires $\varepsilon>0$.

\begin{theorem}[Compatible fiber transport]
\label{thm:transport}
For a finite bank and $\varepsilon>0$, the population field
$v^\star(u,t)=\mathbb E[U_1-U_0\mid U_t=u]$ has a smooth representative whose exact ODE transports the Gaussian source to $p_{1,i}^\varepsilon$.
A valid decoder then gives $X_1\sim\varphi_{i\#}p_{1,i}^\varepsilon$ and $q(X_1)=z^\star$.
\end{theorem}
\begin{proof}
Conditional expectation minimizes the square loss, and differentiating
$\mathbb E f(U_t)$ for compactly supported smooth $f$ gives the weak continuity equation with velocity $v^\star$~\citep{lipman2023flow,albergo2025stochastic}.
For the finite Gaussian mixture in \eqnref{eq:method-smoothed-target}, each component of $U_t$ has variance
$s_t^2=(1-t)^2+\varepsilon^2t^2$, which is bounded away from zero for $\varepsilon>0$.
Hence $v^\star$ is smooth with at most linear growth, giving a unique global flow with endpoint law $p_{1,i}^\varepsilon$.
Decoding gives the stated pushforward, while Theorem~\ref{thm:decoder} gives $q(X_1)=z^\star$.
\end{proof}
This is a specialization of established flow-matching and interpolant constructions, not a guarantee for a fitted finite-step field or an atomic endpoint.
Sampling local decoder $i$ with its target mass gives the associated physical mixture.
Smoothing and subsequent screening may change the ideal unsmoothed law.

\paragraph{Ambient carrier implementation.}
\label{app:carrier}
For a metric-orthonormal frame $V_i$, let $a=V_iu$ and $P_i=V_iV_i^\top M_i$.
Then
$\|P_iv_\theta^{\rm car}(V_iu_t,t)-(a_1-a_0)\|_{M_i}^2
=\|V_i^\top M_iP_iv_\theta^{\rm car}(V_iu_t,t)-(u_1-u_0)\|^2$.
Thus the projected carrier objective equals intrinsic-coordinate regression.
The nonlinear fiber trajectory is $\varphi_i(u_t)$, not the affine carrier path.
A zero-dimensional chart needs neither an ODE nor the dimension-normalized loss.

\paragraph{Training and inference.}
\label{app:algorithm}
Beyond the procedure in \secref{sec:methods:dynamics}, training normalizes the positive chart masses of \eqnref{eq:method-chart-masses} before fitting chart probabilities and conditional velocities.
Conditioning must distinguish the target requests and chart geometry being modeled, and chart setup and numerical screening are part of inference cost.

\subsection{Projectable dynamics and group equivariance}
\label{app:dynamics}

\begin{theorem}[Projectable transport]
\label{thm:projectability}
Suppose classical fields $v_t,\bar v_t$ satisfy $Dq_xv_t(x)=\bar v_t(q(x))$ and have unique flows $\Phi_{s,t},\bar\Phi_{s,t}$ on a common regular domain and interval.
Then
\begin{equation}
 q\circ\Phi_{s,t}=\bar\Phi_{s,t}\circ q,\qquad
 q_\#(\Phi_{s,t\#}\mu_s)=\bar\Phi_{s,t\#}(q_\#\mu_s)
 \label{eq:method-flow-commutation}
\end{equation}
for initial laws supported on that domain.
\end{theorem}
\begin{proof}
The chain rule gives $\frac{\mathrm d}{\mathrm dt}q(\Phi_{s,t}(x))=\bar v_t(q(\Phi_{s,t}(x)))$.
This quotient ODE starts at $q(x)$, so uniqueness proves the first identity; applying it to a random initial point proves the second.
Conversely, differentiating the commuting identity at $t=s$ yields projectability.
\end{proof}
The parameterization \eqnref{eq:method-velocity} satisfies the condition because $DqL=I$ and $DqP^V=0$.
Every supported projectable field admits this decomposition.
These are continuous-time statements; discretization and approximate inverse errors are evaluated separately.
\label{app:projectability-proof}

\paragraph{Horizontal motion alone.}
For $q(x_1,x_2)=x_1$ and Euclidean metric, $v=(x_2,0)$ is horizontal but has representative-dependent quotient velocity $Dq\,v=x_2$.
Its flow $(x_1+tx_2,x_2)$ sends equal initial quotient values to different ones.
The correct horizontal term is the lift of one shared quotient field, $L_x\bar v_t(q(x))$.

\begin{corollary}[Group-equivariant special case]
\label{cor:group}
Under the theorem's flow assumptions, suppose a smooth free proper isometric group action has orbits equal to the fibers of $q$.
If $w_\theta(g\cdot x,t)=Dg_xw_\theta(x,t)$, then the field in \eqnref{eq:method-velocity} obeys
$\Phi_{s,t}(g\cdot x)=g\cdot\Phi_{s,t}(x)$.
\end{corollary}
\begin{proof}
Differentiating $q(g\cdot x)=q(x)$ gives $Dq_{g\cdot x}Dg_x=Dq_x$.
Thus $Dg_x$ maps vertical spaces onto vertical spaces; isometry also preserves their orthogonal complements.
Consequently $P^V_{g\cdot x}Dg_x=Dg_xP^V_x$ and, by uniqueness of the horizontal lift, $L_{g\cdot x}=Dg_xL_x$.
The total field is equivariant, so flow uniqueness proves the result.
\end{proof}
\label{app:group-proof}
This recovers the standard equivariant-flow implication~\citep{kohler2020equivariant}.
It concerns fixed context; a simultaneous action on scene and configuration requires additional context compatibility.
An arbitrary cost-sensitive fiber law need not be group-invariant.

\subsection{Approximation error and the scope of the guarantees}
\label{app:error-analysis}

\paragraph{Learned behavior and physical behavior.}
The identities in \eqnref{eq:app-completion-consistency} hold for $q$ and $\Btilde=\psi\circ q$.
They do not prove that the inferred relation is the physically relevant one.
Assume on the generated support
$\|B-\Bhat\|\le\varepsilon_B$, $\|\Bhat-\Btilde\|\le\varepsilon_R$, and that $\psi$ is $L_\psi$-Lipschitz.
For numerically decoded configurations satisfying $\|q(\widehat X)-z^\star\|\le\delta_q$ and the same bound for $\widehat X'$, \eqnref{eq:app-behavior-error} gives
\begin{equation}
 \|B(\widehat X)-B(\widehat X')\|
 \le2(\varepsilon_B+\varepsilon_R)+2L_\psi\delta_q.
 \label{eq:app:physical-behavior-bound}
\end{equation}
For a requested behavior vector $b_{\rm goal}$, the one-sample bound is
\begin{equation}
 \|B(\widehat X)-b_{\rm goal}\|
 \le\varepsilon_B+\varepsilon_R+L_\psi\delta_q
 +\|\psi(z^\star)-b_{\rm goal}\|.
 \label{eq:app:goal-error}
\end{equation}
The final term is a goal-selection error, which representative transport cannot remove.
The proofs insert $\Bhat$, $\Btilde$, and $\psi(z^\star)$ and apply the triangle inequality.
Uniform assumptions can be replaced by expected errors under the generated law when only an expected claim is desired.
An average error under the training law does not supply either generated-law or uniform calibration without additional distributional control.

\paragraph{Value accuracy does not calibrate the coarea law.}
On $\mathbb R^2$, take $q_0(x,y)=x$ and, for $0<a<1$, let
\begin{equation}
 q_n(x,y)=x+\frac{a}{n}\sin(nx)h(y),\qquad
 h(y)\in[0,1]\text{ smooth and nonconstant}.
 \label{eq:app:coarea-counterexample}
\end{equation}
Then $\|q_n-q_0\|_\infty\le a/n$, while $\partial_xq_n\ge1-a$.
For each fixed $y$, strict monotonicity in $x$ and $q_n(0,y)=0$ show that every selected zero fiber is exactly $\{(0,y)\}$.
Nevertheless, on this fiber $J_{q_n}(0,y)=1+ah(y)$ and $J_{q_0}=1$.
With the same standard Gaussian reference and zero cost, their conditional densities are
\begin{equation}
 p_n(y)=\frac{\phi_{\rm G}(y)/(1+ah(y))}
 {\int\phi_{\rm G}(v)/(1+ah(v))\dd v},\qquad p_0(y)=\phi_{\rm G}(y),
 \label{eq:app:coarea-law-counterexample}
\end{equation}
where $\phi_{\rm G}$ is the standard Gaussian density.
The discrepancy persists independently of $n$.
Thus vanishing value error, an identical selected fiber, exact constraint satisfaction, and exact transport to the learned law do not imply convergence to the true map's coarea conditional.
The maps are not merely invertible output-coordinate changes of $q_0$, since they change the surrounding level sets.
Derivative and coarea calibration are separate requirements.

\paragraph{Stability under identified-coordinate convergence.}
\label{app:law-stability}
Consider a fixed finite set of coordinate domains and charts $\varphi_i^{(n)}$ identified with reference charts $\varphi_i^{(0)}$.
Let $b_i^{(n)}$ be the complete unnormalized coordinate weights, including the pulled-back reference, cost, partition, screen, normal Jacobian, and chart volume.
Suppose their decoded images lie in one compact set of diameter $D_K$,
\begin{equation}
 \eta_n=\max_i\sup_u\|\varphi_i^{(n)}(u)-\varphi_i^{(0)}(u)\|\to0,
 \qquad
 \delta_n=\sum_i\|b_i^{(n)}-b_i^{(0)}\|_{L^1}\to0,
 \label{eq:app:identified-stability-assumptions}
\end{equation}
and $Z_0=\sum_i\int b_i^{(0)}>0$.
The normalized coordinate laws have total-variation distance at most $\delta_n/Z_0$.
Indeed, split $b^{(n)}/Z_n-b^{(0)}/Z_0$ using denominator $Z_0$, use $|Z_n-Z_0|\le\delta_n$, and divide the resulting $L^1$ bound by two.
Coupling the shared coordinate mass and using the compact diameter for the remainder gives
\begin{equation}
 W_1(P^{(n)},P^{(0)})\le\eta_n+D_K\frac{\delta_n}{Z_0}\longrightarrow0.
 \label{eq:app:law-stability}
\end{equation}
A concrete sufficient condition is uniform convergence of the reference-density factors on a common compact physical neighborhood, uniform $C^1$ chart and quotient-map convergence there, a common positive rank floor, and convergence of the partition, screen, and tilt factors after pullback, with bounded factors and finite coordinate-domain volume.
For noncompact coordinates, require almost-everywhere convergence of the complete weights and a common integrable dominating function, or assume their $L^1$ convergence directly.
Uniform convergence of factors alone on a physical compact set does not replace the required coordinate-integrability control.

\paragraph{Flow approximation and smoothing errors.}
Couple a population trajectory $U_t^\star$ and a learned trajectory $\widehat U_t$ with the same initial state.
Assume the learned field is $L(t)$-Lipschitz, with integrable $L$, and define
$\epsilon_v(t)=(\mathbb E_{p_t}\|v_\theta(U,t)-v^\star(U,t)\|^2)^{1/2}$.
Their difference obeys a Gr\"onwall bound
\begin{equation}
 \left(\mathbb E\|\widehat U_1-U_1^\star\|^2\right)^{1/2}
 \le\int_0^1\exp\!\left(\int_s^1L(t)\dd t\right)\epsilon_v(s)\dd s.
 \label{eq:app:flow-error}
\end{equation}
To prove it, add and subtract $v_\theta(U_t^\star,t)$ in the derivative of the trajectory difference, use Lipschitz continuity, integrate the scalar inequality, and apply the $L^2$ triangle inequality.
The same coupling bounds $W_2$ of coordinate endpoint laws.
An $L_i$-Lipschitz decoder multiplies this error by at most $L_i$.

For a finite bank, coordinate Gaussian smoothing has decoded error
\begin{equation}
 W_1(\varphi_{i\#}\widehat p_{1,i}^\varepsilon,
       \varphi_{i\#}\widehat p_{1,i})
 \le L_i\varepsilon\,\mathbb E\|\epsilon\|
 \le L_i\varepsilon\sqrt{d_i}.
 \label{eq:app:smoothing-error}
\end{equation}
Use the coupling with the same center to prove this.
A total-variation bound between the atomic bank and its continuous smoothing is not an appropriate vanishing-error claim.

\section{Experimental details and additional results}
\label{app:experiment-details}\label{app:experiment-status}\label{app:method-details}
\subsection{MNIST experiment}
\label{app:representation}

\subsubsection{Behavior, renderer, and data}
\label{app:representation:data}
For source image $I_0$ with digit label $y$, the dimensionless transformation vector is
$p=(\theta,t_x,t_y,s,w)\in\mathbb R^5$.
A fixed image-dependent orthogonal matrix $C_{I_0}$ from image moments defines local coordinates $a=C_{I_0}^\top p$.
The renderer $F_{I_0}(a)$ uses bilinear affine warping with angle $120\theta$ degrees, normalized-grid translations $(16t_x/28,16t_y/28)$, and shear $4s/15$.
Thickness blends the warped image with its $3\times3$ dilation or erosion with weight $\min(|w|,0.8)$.
These are coordinates of prescribed image transformations, not a claim that all image pixels form one regular quotient manifold.

All seven contexts retain digit identity and the additional quantity in Table~\ref{tab:image-contexts}.
Set $r_{\rm img}=(t_x^2+t_y^2)^{1/2}$ and
$g_{\rm img}(r)=u(r)^2[3-2u(r)]$, with $u(r)=\min(1,\max(0,(r-0.28)/0.12))$.
The gate is zero for $r\le0.28$, one for $r\ge0.40$, and interpolates smoothly between these regions.
\begin{table}[t]
\centering\small
\begin{tabular}{@{}lll@{}}\toprule
Context & Additional retained quantity & Regular vertical dimension\\\midrule
Identity & None & $5$\\
Orientation & $(\sin\pi\theta,\cos\pi\theta)$ & $4$\\
Position & $(t_x,t_y)$ & $3$\\
Thickness & $w$ & $4$\\
Slant & $s$ & $4$\\
Radial position & $r_{\rm img}$ & $4$ for $r_{\rm img}>0$\\
State-dependent orientation & $g_{\rm img}(r_{\rm img})\theta$ & $5$ inside, otherwise $4$\\
\bottomrule\end{tabular}
\caption{MNIST contexts and local invariant dimensions.
All contexts retain digit identity, and ``inside'' denotes $r_{\rm img}\le0.28$.}
\label{tab:image-contexts}
\vspace{-7mm}
\end{table}

The four diagnostic offsets are
\begin{equation}
 \Delta_{\rm img}=\begin{pmatrix}
 0&0&0&0&0\\ 0.18&0.20&-0.12&0&0\\ -0.16&-0.10&0.20&0.15&0\\ 0.10&0&0&-0.18&0.22
 \end{pmatrix}.
 \label{eq:app:image-offsets}
\end{equation}
Each response concatenates a ten-dimensional one-hot label and eight context-masked geometric channels, giving $72$ channels over the four diagnostics.
Orientation, position, thickness, and slant use the offset transformation.
The radial and state-dependent channels instead add prescribed response offsets $\Delta_{\pi,1}$ and $0.05\Delta_{\pi,1}$ to the original radial and gated-orientation responses.
They do not recompute the radius after a translated image transformation.
This preserves the intended invariant directions of the base response and defines the deterministic signature $B_c^{\rm img}(I_0,a)$.

A training tuple contains an anchor, two equivalent images, and one distinct image.
Equivalent handwriting instances share the source digit class and retained quantities.
Within the transition annulus, equivalent samples keep rotation and position fixed.
Distinct images use a different digit for identity and the same digit with a different discretized retained target in other contexts.
The auxiliary class counts are $(10,40,90,30,30,30,50)$.
Rotation boundaries are $(-0.33,0,0.33)$, position, slant, and thickness use $(-0.22,0.22)$, and radius uses $(0.30,0.52)$.
These labels supervise an auxiliary task and do not replace continuous behavioral equivalence.

We partition the $60{,}000$ MNIST training images into $50{,}000$ for training and two separate sets of $5{,}000$ for validation, with seeds fixed at $1729$~\citep{lecun1998gradient}.
We use $600$ images from each validation set; one selects the numerical rank condition and the other selects the trained model.
Equivalent and distinct images come from the same partition as the corresponding input.
Evaluation uses the $10{,}000$ MNIST test images across all seven contexts, giving $70{,}000$ input--context pairs; no test images are used for training or validation-only selection.
Training and evaluation use the same distribution of transformations, with $(\theta,t_x,t_y,s)\in[-0.75,0.75]^4$ and $w\in[-0.60,0.60]$.
Both slant and thickness vary in each image.
For the context retaining $r_{\rm img}$, we sample $r_{\rm img}\in[0.18,0.75]$.
For state-dependent orientation, we sample $r_{\rm img}$ from $[0.04,0.22]$, $[0.30,0.38]$, or $[0.44,0.72]$ with probabilities $0.4$, $0.2$, and $0.4$, respectively.

\subsubsection{Recorded encoder and objectives}
\label{app:representation:objective}
The MNIST encoder $E_c$, whose normalized output $\bar E_c$ instantiates $q_c$ in \secref{sec:experiments:representation}, has four $3\times3$ convolutional layers with widths (32, 64, 96, 128), batch normalization, GELU, pooling after the second layer, and $4\times4$ spatial pooling.
A linear projection maps the $2048$ spatial features into $128$ dimensions, with $\operatorname{LayerNorm}$ and GELU.
A $16$-dimensional context embedding and two-layer head produce the representation.
The original models match approximately $755$k parameters by adjusting head widths; SFA adds generative parameters.
Inference uses image and context only.

For $\bar E_c=E_c/\max(\|E_c\|,10^{-8})$, centered finite differences of step $0.04$ on $24$ anchors give the encoder differential $J_E=D_a\bar E_c(F_{I_0}(a))$.
Response differences of step $0.05$ supply a detached projector $P_V$ from right singular vectors below absolute threshold $0.10$.
Analytic response derivatives are used for evaluation and the ground-truth control.
Write $P_H=I_5-P_V$, $d=\operatorname{tr}P_V$, and $r=5-d$.
For an orthonormal horizontal frame $H$ with $HH^\top=P_H$, let $\sigma_j(A)=\sqrt{\lambda_j(A^\top A)}$.
The losses used by the MNIST experiment runs are
\begin{equation}
 \mathcal L_V^{\rm img}=\mathbb E\!\left[\frac{\|J_EP_V\|_F^2}{d}\,\middle|\,d>0\right],\qquad
 \mathcal L_H^{\rm img}=\mathbb E\!\left[
 \frac{1}{r}\sum_{j=1}^{r}\left[0.7-\sigma_j(J_EH)\right]_+^2\,\middle|\,r>0\right].
 \label{eq:app:recorded-image-jacobian-losses}
\end{equation}
The horizontal objective uses all $r$ directions.
These objectives do not enforce exact equivalence throughout the space (\appref{app:representation-proof}).

A soft projector head predicts $\widehat P=U\operatorname{diag}(m)U^\top$ using a QR-orthonormal frame and sigmoid weights.
Its losses are $\mathcal L_P=\mathbb E\|\widehat P-P_V\|_F^2/5$ and $\mathcal L_d=\mathbb E(\mathbf1^\top m-d)^2$.
A finite-perturbation term $\mathcal L_f$ matches normalized encodings after a length-$0.12$ step along the normalized projection of $(0.41,-0.53,0.31,0.67,-0.23)$, skipping a zero projection.
Such a straight tangent step is a finite approximation, not an exact curved-fiber motion.

A paired-feature head predicts $T_{ij}(a)=R_{ij}a+t_{ij}$ with a Cayley-parameterized orthogonal $R_{ij}$.
Define $D_T(T,T')=\|R-R'\|_F^2/25+\|t-t'\|^2/5$.
The transition losses are
\begin{equation}
 \begin{aligned}
 \mathcal L_{\rm id}&=\mathbb E D_T(T_{ii},{\rm id}),&
 \mathcal L_{\rm inv}&=\mathbb E D_T(T_{ji}\circ T_{ij},{\rm id}),\\
 \mathcal L_{\rm comp}&=\mathbb E D_T(T_{ik},T_{jk}\circ T_{ij}),&
 \mathcal L_{\rm coord}&=\mathbb E\|T_{ij}(a_i)-a_j\|^2/5,\\
 \mathcal L_{\rm transport}&=\mathbb E\|R_{ij}P_{V,i}R_{ij}^\top-P_{V,j}\|_F^2/25.
 \end{aligned}
 \label{eq:app:image-transitions}
\end{equation}
These losses use known transformation coordinates and detached projectors on equivalent same-context tuples; they encourage consistency but do not certify an exact generative atlas.

The complete MNIST experiment objective is
\begin{equation}
 \begin{aligned}
 \mathcal L_{\rm img}={}&2\mathcal L_{\rm task}+0.3\mathcal L_{\rm contrast}+0.5\mathcal L_{\rm response}
 +0.8\mathcal L_P+0.03\mathcal L_d+0.1\mathcal L_f\\
 &+5\mathcal L_V^{\rm img}+12\mathcal L_H^{\rm img}
 +0.1(\mathcal L_{\rm id}+\mathcal L_{\rm inv})+0.2\mathcal L_{\rm comp}
 +0.3(\mathcal L_{\rm coord}+\mathcal L_{\rm transport}).
 \end{aligned}
 \label{eq:app:image-objective}
\end{equation}
The task loss is context-specific cross-entropy and response regression is mean squared error, averaged across the four tuple members.
The within-context contrastive temperature is $0.1$, with positive weights proportional to
$\exp[-\|B_i^{\rm img}-B_j^{\rm img}\|/(0.08\sqrt{72})]$, normalized per anchor.

Table~\ref{tab:mnist-objective-motivations} summarizes the role of each term in \eqnref{eq:app:image-objective}, grouped by its supervision mechanism.
Here $\mathcal L_J$ denotes the two encoder-Jacobian objectives and $\mathcal L_T$ denotes the five transition objectives.

\begin{table}[!t]
\centering
\footnotesize
\setlength{\tabcolsep}{4pt}
\renewcommand{\arraystretch}{1.18}
\begin{tabularx}{\linewidth}{@{}>{\raggedright\arraybackslash}p{0.19\linewidth}>{\raggedright\arraybackslash}p{0.08\linewidth}>{\raggedright\arraybackslash}X@{}}
\toprule
\textbf{Objective group} & \textbf{Loss} & \textbf{Motivation}\\
\midrule
\textbf{Behavioral supervision} & $\mathcal L_{\rm task}$ & Preserve task-relevant distinctions through context-specific classification, preventing different outcomes from collapsing into the same representation.\\
 & $\mathcal L_{\rm contrast}$ & Bring behaviorally equivalent inputs closer while separating those with different outcomes, organizing the quotient representation.\\
 & $\mathcal L_{\rm response}$ & Preserve continuous task-relevant behavior beyond discrete classification labels through response regression.\\
\midrule
\textbf{Projector/dimension supervision} & $\mathcal L_P$ & Learn the local vertical projector $P_V$, identifying transformation directions that preserve behavior.\\
 & $\mathcal L_d$ & Recover the dimension of the vertical subspace, allowing the number of invariant directions to vary across contexts and realizations.\\
\midrule
\textbf{Finite-perturbation invariance} & $\mathcal L_f$ & Encourage representation consistency under finite displacements along vertical directions, complementing infinitesimal Jacobian supervision.\\
\midrule
\textbf{Encoder-Jacobian supervision ($\mathcal L_J$)} & $\mathcal L_V^{\rm img}$ & Suppress encoder sensitivity along behavior-preserving directions, encouraging $J_EP_V\approx0$.\\
 & $\mathcal L_H^{\rm img}$ & Maintain sensitivity along every independent behavior-changing direction, preventing representation collapse and preserving local quotient rank.\\
\midrule
\textbf{Transition supervision ($\mathcal L_T$)} & $\mathcal L_{\rm id}$ & Enforce identity consistency, so a coordinate transition from a realization to itself acts as the identity.\\
 & $\mathcal L_{\rm inv}$ & Enforce inverse consistency, so forward and backward coordinate transitions approximately cancel.\\
 & $\mathcal L_{\rm comp}$ & Enforce composition consistency, so direct transitions agree with transitions through intermediate equivalent realizations.\\
 & $\mathcal L_{\rm coord}$ & Anchor learned transitions to observed transformation coordinates, preventing algebraically consistent but geometrically incorrect mappings.\\
 & $\mathcal L_{\rm transport}$ & Consistently transport vertical subspaces between equivalent realizations, aligning their local geometry.\\
\bottomrule
\end{tabularx}
\caption{\textbf{Motivation for the MNIST training objectives.} All terms occur in \eqnref{eq:app:image-objective}; the encoder-Jacobian terms are defined in \eqnref{eq:app:recorded-image-jacobian-losses}, and the transition terms in \eqnref{eq:app:image-transitions}. The auxiliary transition losses use known transformation coordinates and detached response-derived projectors.}
\label{tab:mnist-objective-motivations}
\end{table}

\paragraph{Objective ablations.}
We ablate the geometry-specific components of \eqnref{eq:app:image-objective} while retaining all other losses and the same training protocol.
Each row of \tabref{tab:mnist-leave-one-out-ablation} removes one objective group of \tabref{tab:mnist-objective-motivations}.

\begin{table}[h]
\centering
\setlength{\tabcolsep}{4pt}

\resizebox{0.65\linewidth}{!}{%
\begin{tabular}{@{}lccc@{}}
\toprule
Variant &
AUROC $\uparrow$ &
Subspace F1 $\uparrow$ &
Rank (\%) $\uparrow$ \\
\midrule
\textbf{Full model}
& $\mathbf{0.750}$ & $\mathbf{0.917}$ & $\mathbf{82.1}$ \\

w/o projector/dimension supervision
& $0.749$ & $0.812$ & $61.2$ \\

w/o finite-perturbation invariance
& $0.748$ & $0.904$ & $81.8$ \\

w/o encoder-Jacobian supervision
& $0.685$ & $0.610$ & $14.7$ \\

w/o transition supervision
& $0.734$ & $0.881$ & $74.4$ \\
\bottomrule
\end{tabular}%
}

\caption{
Component-removal ablation of the MNIST training objective.
Each row removes one loss group from the full model while retaining all others.
Values are six-seed means.
}
\label{tab:mnist-leave-one-out-ablation}
\vspace{-6mm}
\end{table}

Removing encoder-Jacobian supervision produces the largest degradation across all three metrics, reducing AUROC from $0.750$ to $0.685$, subspace F1 from $0.917$ to $0.610$, and rank accuracy from $82.1\%$ to $14.7\%$.
This supports directly shaping the encoder differential as the main mechanism for recovering behavior-preserving directions and their dimension.
Removing projector/dimension supervision also reduces geometric recovery while leaving AUROC nearly unchanged, indicating that these auxiliary objectives primarily support local geometry rather than pairwise equivalence discrimination.
Removing transition supervision gives smaller but consistent reductions across the three metrics, supporting its complementary role in aligning local geometry across equivalent realizations.
Finite-perturbation invariance has only a small effect on the reported means, suggesting that it acts as an auxiliary consistency term rather than the primary source of geometric recovery.

\begin{figure*}[t]
\centering
\setlength{\tabcolsep}{3pt}%
\begin{tabular}{@{}ccc@{}}
\includegraphics[width=0.33\textwidth,trim={0bp 74bp 0bp 110bp},clip]{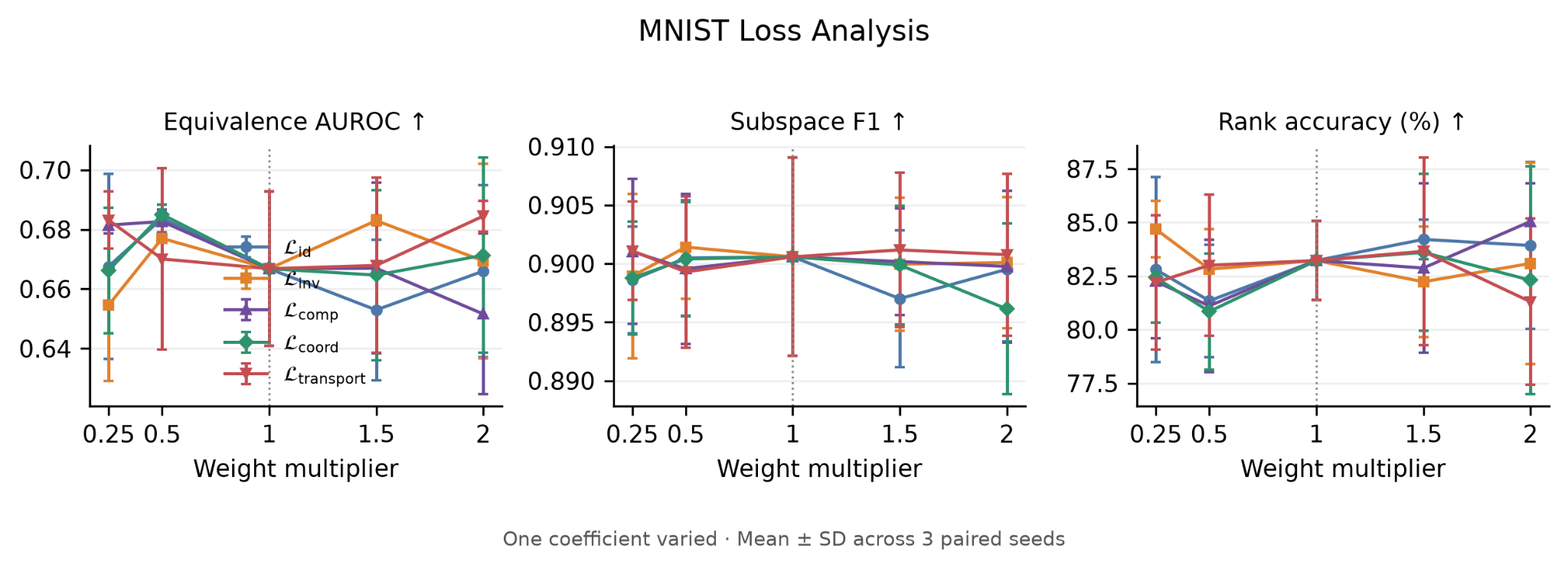} &
\includegraphics[width=0.33\textwidth,trim={0bp 20bp 0bp 110bp},clip]{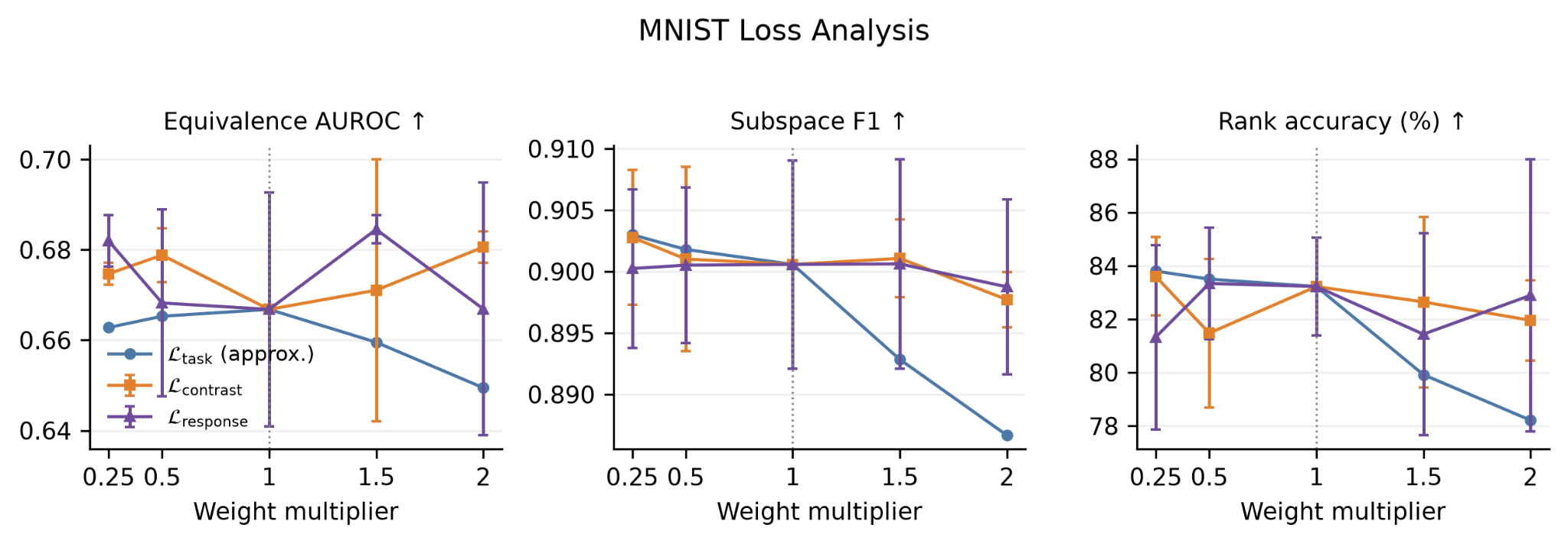} &
\includegraphics[width=0.33\textwidth,trim={0bp 15bp 0bp 110bp},clip]{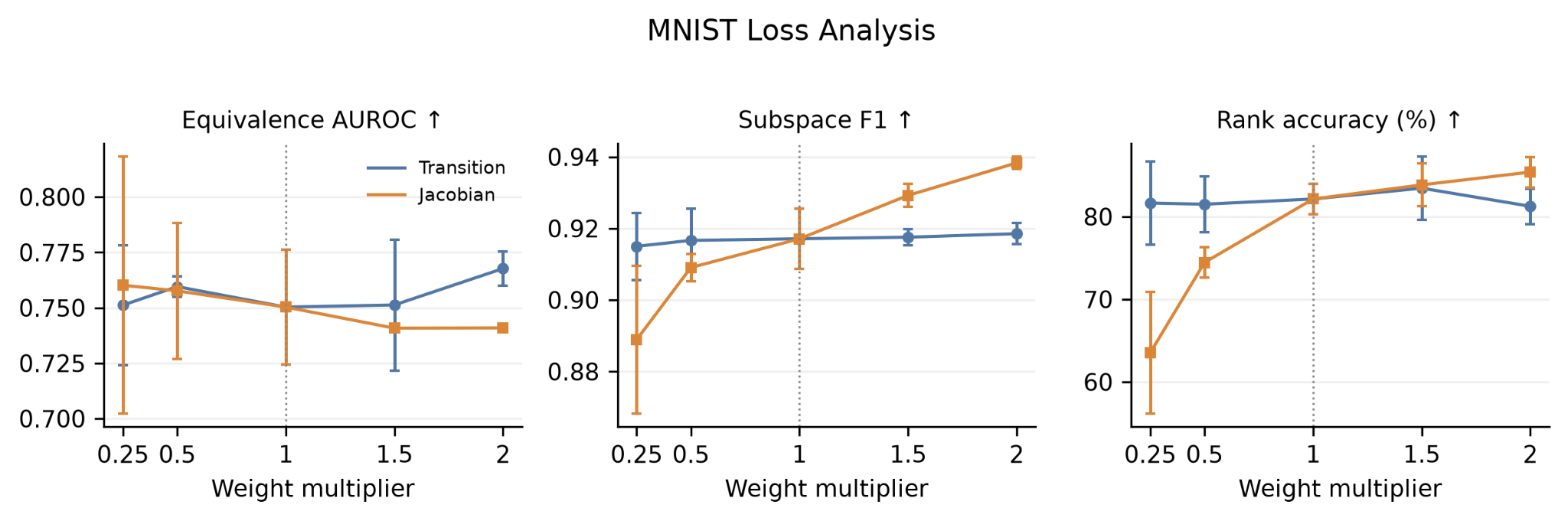}\\[-1pt]
\scriptsize (a) Individual transition losses &
\scriptsize (b) Behavioral supervision losses &
\scriptsize (c) Grouped transition and Jacobian losses
\end{tabular}
\caption{\textbf{MNIST loss-weight sensitivity.} One coefficient (or the specified loss group) is rescaled per sweep while other coefficients remain fixed. Markers and error bars indicate mean $\pm$ standard deviation over three paired seeds. Dotted vertical lines indicate the recorded multiplier $1$. The left panel varies $\mathcal L_{\rm id}$, $\mathcal L_{\rm inv}$, $\mathcal L_{\rm comp}$, $\mathcal L_{\rm coord}$, and $\mathcal L_{\rm transport}$; the middle varies the behavioral losses (its $\mathcal L_{\rm task}$ curve is approximate); the right varies transition- and Jacobian-loss groups.}
\label{fig:mnist-loss-weight-sensitivity}
\vspace{-5mm}
\end{figure*}

\paragraph{Loss-weight sensitivity.}
We vary one loss coefficient at a time over multipliers $\{0.25,0.5,1,1.5,2\}$ of its recorded value in \eqnref{eq:app:image-objective}, with the other coefficients fixed within each sweep.
\figref{fig:mnist-loss-weight-sensitivity} reports the results over three paired seeds.
The individual-coefficient sweeps and grouped-coefficient sweep show different reference AUROC levels, so their absolute scores should not be interpreted as a matched comparison across sweep sets.

\subsubsection{Baselines, optimization, and metrics}
\label{app:representation:protocol}
Every model uses task supervision.
Augmentation consistency additionally matches augmented normalized encodings.
C4 rotation pooling averages features over four right-angle rotations, while eight-angle rotation pooling uses eight evenly spaced rotations.
Rotation--translation pooling averages features over twenty views formed by four rotations and five translations.
These finite pooling constructions do not guarantee exact continuous rotation or translation invariance.
The $C_8$ feature model keeps the eight ordered orientation features instead of pooling.
STN learns an affine alignment~\citep{jaderberg2015spatial}.
These geometric baselines do not receive the behavioral response loss.
SupCon uses shared task labels~\citep{khosla2020supervised}, while the behavior-based contrastive baseline uses the same task, response regression, and response-weighted contrastive terms as our base objective.

The fixed subspace baseline uses one projector per context.
The ground-truth and learned subspace-head baselines receive analytic and response-derived directions, respectively.
These controls use base, projector, dimension, and finite-perturbation terms, without the encoder-Jacobian and transition losses.
They are not encoders with exact oracle invariance.
Since these controls use different heads and objectives, the comparison tests the complete construction.
The non-SFA methods use six seeds, ten epochs, batch size $128$, $3{,}900$ updates after dropping incomplete batches, AdamW learning rate $3\times10^{-4}$, weight decay $10^{-4}$, and gradient clipping at $5$.
The geometry heads use learning rate $2\times10^{-3}$; both learning rates follow $\eta_e=\eta_0[1+\cos(\pi e/10)]/2$, $e=0,\ldots,10$.
Shared loss weights, training identities, and held-out samples are matched; checkpoint selection uses validation data only.
Equal updates do not imply equal compute for multi-view or finite-difference objectives.

\paragraph{Structured Flow Autoencoder control.}
The SFA row adapts the continuous Gaussian-latent model of \citet{xu2026structured} to the same image and context inputs.
Its clean-image posterior mean uses the benchmark encoder, with additional time and diagonal-variance heads and a two-layer width-$512$ conditional velocity decoder.
The decoder receives the noisy image, latent sample, context, and time.
Training retains the released single-sample velocity-regression objective, minimum noise scale $10^{-4}$, and latent norm coefficient $0.01$.
It also receives the shared task, response, contrastive, projector, dimension, and finite-perturbation losses, but not our encoder-differential or transition terms.
Thus the comparison tests generative training under shared observable supervision, rather than reproducing unsupervised SFA.
Three development pilots select a generative-loss weight of $10$ from $\{0.1,1,10\}$.
Six fresh seeds use ten epochs and the same data and update budget, with additional parameters and pilot compute rather than an equal-compute claim.
Evaluation uses the normalized deterministic clean posterior mean and the same metric definitions, with geometric scores evaluated on $1{,}024$ held-out anchors across all seven contexts.
The generative decoder is not used to produce the evaluated representation.

Equivalence AUROC scores pairs by negative Euclidean distance between normalized encodings.
For geometric evaluation, let $J_E=U\operatorname{diag}(\sigma_1,\ldots,\sigma_5)V^\top$, with $\sigma_1\ge\cdots\ge\sigma_5\ge0$ and $V=[v_1,\ldots,v_5]$.
The selected invariant directions define
\[
 \widehat P_V=\sum_{j=1}^{5}\mathbf1[\sigma_j\le\max(a,b\sigma_1)]v_jv_j^\top.
\]
The first validation set selects $(a,b)$ from
\[
\begin{aligned}
 a&\in\{0,0.01,0.02,0.04,0.08,0.12,0.16,0.24,0.32,0.48,0.64,0.96,1.28\},\\
 b&\in\{0.05,0.10,0.15,0.22,0.32\},
\end{aligned}
\]
using rank accuracy with equal weighting of the true dimensions $3$, $4$, and $5$.
Ties use lower $a$, then lower $b$.
The metrics are
\begin{equation}
 F_{\rm enc}=\frac{2\operatorname{tr}(\widehat P_VP_V)}{\widehat d+d},\qquad
 R_{\rm enc}=\mathbb E\mathbf1[\widehat d=d],\qquad
 d=\operatorname{tr}P_V,\quad\widehat d=\operatorname{tr}\widehat P_V.
 \label{eq:app:image-metrics}
\end{equation}
The same numerical rank condition applies to all contexts, including identity.
For all methods, the other validation set selects the trained model using
\[
 S=\frac{0.5}{7}\sum_{c=1}^{7}\mathrm{AUROC}_c
 +\frac{0.25}{3}\sum_{k\in\{3,4,5\}}\Pr(\widehat d=d\mid d=k)
 +\frac{0.25}{7}\sum_{c=1}^{7}R_{{\rm enc},c}.
\]
All models use the selected numerical rank condition at evaluation, with geometric metrics computed on $1{,}024$ separate test images across all seven contexts.
Results are reported as seed means; differences without uncertainty estimates are descriptive.

\subsubsection{Encoder sensitivity and context-dependent organization}
\label{app:mnist-visualizations}

\begin{figure}[t]
\centering
\includegraphics[width=\linewidth,trim={0 25bp 0 0},clip]{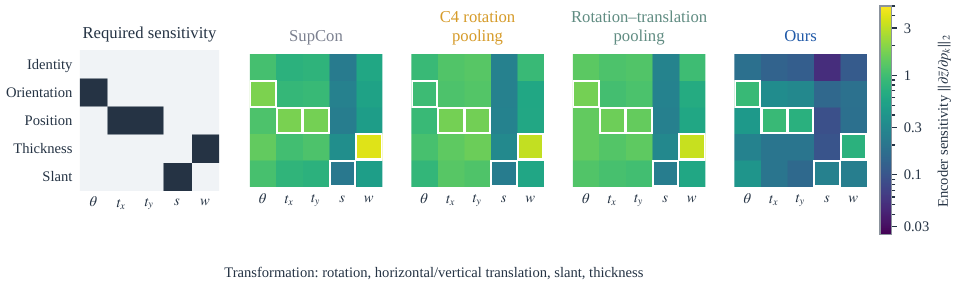}
\vspace{-5mm}
\caption{\textbf{Task-dependent encoder sensitivity.}
Rows are five task contexts and columns are rotation, horizontal/vertical translation, slant, and thickness.
Black reference cells and white outlines mark behavior-changing coordinates.
Measured cells show Jacobian-column norms of the normalized encoder, averaged over the same $40$ held-out MNIST images and six seeds, using finite-difference step $0.04$ and one shared logarithmic scale.
Ours more selectively suppresses the unmarked coordinates.}
\label{fig:mnist-encoder-sensitivity}
\vspace{-5mm}
\end{figure}

We use separately trained models with the same objectives and training protocols as Table~\ref{tab:mnist-results}.
The pooling baselines shown in both figures are C4 rotation pooling and rotation--translation pooling.
Figure~\ref{fig:mnist-encoder-sensitivity} shows that ours suppresses sensitivity to task-irrelevant transformations while retaining sensitivity to the requested quantities.
The same rotation is suppressed under identity context and retained under orientation context, illustrating selective rather than uniform invariance.
The slant context retains sensitivity to slant with lower sensitivity to translation and thickness, while rotation remains more sensitive.

\begin{figure}[t]
\centering
\includegraphics[width=\linewidth]{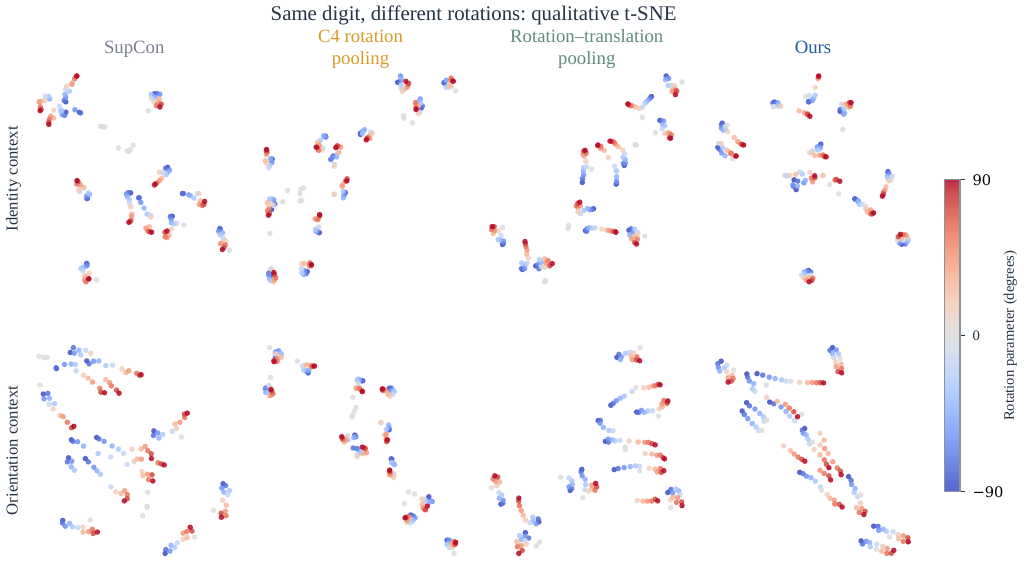}
\caption{\textbf{Identity and orientation contexts in t-SNE.}
Each panel uses the same $12$ held-out handwritten sevens at $13$ rotations from $-90^\circ$ to $90^\circ$, matching the experiment's rotation range and colored by angle.
Normalized features from checkpoint seed $1$ are embedded independently with identical settings (perplexity $20$, PCA initialization, random seed $73$, no whitening).
Ours shows compact source groups under identity context and a directional rotation pattern under orientation context.
The plots are qualitative; independently fitted coordinates do not share a distance scale.}
\label{fig:mnist-context-tsne}
\vspace{-5mm}
\end{figure}

Figure~\ref{fig:mnist-context-tsne} complements this local measurement with views of the same handwritten sevens across the experiment's rotation range.
Under identity context, ours groups each source's rotated views compactly; under orientation context, a clear angle-dependent color gradient emerges across sources.
This illustrates context-dependent organization within one digit class, rather than separation between digit classes.

\subsection{Language experiment}
\label{app:language}

\paragraph{Data and equivalence labels.}
Executable questions are derived from CFQ~\citep{keysers2020measuring}.
Rewrites change active/passive voice, conjunction order, or wording; their unseen compositions test generalization.
Further pairs change negation or quantity.
Source-question families and their derivatives are disjoint across splits:
$3098/464/210$ source questions and $110674/16456/17650$ sentences for training/development/test.
This is a controlled CFQ-derived task, not the standard MCD benchmark.
The four test subsets contain $21{,}594$ labeled pairs and $724$ unresolved pairs.
Positive certificates identify executable programs after canonical variable renaming and atom ordering, retaining inequalities and negation/quantity guards.
An observed answer disagreement certifies a negative.
Finite-world agreement alone supplies no positive certificate, and unresolved pairs are excluded from AUROC and FPR$_{95}$.

\paragraph{Worlds and information access.}
Each world contains $16$ entities; query answers are their binary indicators.
Unary facts are sampled independently with probability $0.5$, and binary-relation densities cycle through $0.05,0.15,0.35$.
Responses across $32$ worlds instantiate $B_c^{\mathcal W}$ as $512$ answer channels used for behavior supervision.
The selected panel is drawn from $352$ candidates by a training-query-only greedy distinction criterion with diminishing reward for already distinguished pairs.
Final labels use certificates and disagreements on the frozen selected/random panels and $256$ fresh worlds generated after model and threshold selection.
All methods use the same final pairs; panel selection costs additional executions.
Every inference path uses text only, without queries, identifiers, observed test answers, or an execution engine.

\paragraph{BERT model and objectives.}
BERT-base-uncased~\citep{devlin2019bert} mean-pools nonspecial, nonpadding tokens and predicts the $512$-dimensional finite behavior signature $\widehat B_c^{\mathcal W}(x)$ through a width-$512$ GELU head.
Our $128$-dimensional quotient code instantiates \eqnref{eq:app-completion}, with the centering vector and orthonormal projection rows obtained from principal components of training behavior vectors only.
The complementary reconstruction uses a width-$512$ GELU residual.

Our model combines behavior prediction, complementary reconstruction with weight $0.1$, and the pair objective.
The pair objective minimizes squared distance between normalized codes for certified equivalent pairs, applies a unit-margin squared hinge to witnessed negatives, and for unresolved pairs matches code distance to the distance between normalized centered observed behaviors with weight $0.1$.
The loss differentiates through the deployed text-to-code pathway.
The autoencoder omits the pair objective, while SupCon, weighted contrastive learning, and RNC use their respective representation objectives.
RNC~\citep{zha2023rank} orders pairs by $L^1$ behavior distance, retains ties, and trains with negative Euclidean distances between unnormalized codes.
Evaluation normalizes the codes of all methods.

Development pilots use $1{,}500$ updates to select answer MSE versus binary cross-entropy and pair weight in $\{0.3,1\}$.
RNC additionally selects temperature in $\{0.1,0.5,2\}$.
Final models restart from pretrained weights for seeds $17,29,43$ and train for $5{,}000$ updates with batch size $128$, backbone and head learning rates $2\times10^{-5}$ and $10^{-4}$, weight decay $0.01$, and $10\%$ warmup.
Validation every $500$ steps selects mean AUROC over the original, single-rewrite, and negation/quantity subsets, breaking ties by answer MSE.
Backbone, sentence streams, code dimension, and update budgets are shared, while head parameter counts can differ.

\paragraph{Matched pair-loss comparison.}
To separate the representation pathway from differences in pairwise supervision, we additionally compare models trained with the same pair objective.
Both direct-text and predicted-behavior controls share our pair objective, answer supervision, sentence streams, $128$-dimensional representation, and $5{,}000$ backbone updates.
Our model instead applies the fixed projection and complementary reconstruction of \eqnref{eq:app-completion} to the predicted behavior representation.
Ours achieves the highest mean AUROC across all four subsets in \tabref{tab-language-matched}, showing that the advantage remains when pairwise supervision and the backbone training budget are matched.
This comparison evaluates the complete projection and reconstruction construction and does not separately isolate its individual components.

\begin{table}[h]
\centering
\setlength{\tabcolsep}{4pt}
\resizebox{0.8\linewidth}{!}{%
\begin{tabular}{@{}lcccc@{}}
\toprule
Representation & Original & Paraphrases & Negation/quantity & Compositions \\
\midrule
Direct text with exact pair loss
& $0.988424$ & $0.997579$ & $0.998974$ & $0.998391$ \\
Predicted behavior with learned code
& $0.987644$ & $0.996028$ & $0.999702$ & $0.997669$ \\
\textbf{\textit{Ours}}
& $\mathbf{0.997368}$ & $\mathbf{0.999787}$ & $\mathbf{0.999721}$ & $\mathbf{0.999140}$ \\
\bottomrule
\end{tabular}%
}
\caption{BERT comparison with the same answer supervision and pair loss on $32$ selected worlds.
Values are three-seed mean AUROC.
Higher is better, with the highest means in bold.}
\label{tab-language-matched}
\end{table}

\paragraph{Qwen backbone extension.}
We further test whether the same quotient construction transfers to the larger Qwen3-Embedding-0.6B backbone~\citep{zhang2025qwen3embedding}.
Qwen uses last-token pooling and one shared equivalence instruction, with all backbone parameters fine-tuned.
The InfoNCE baseline uses its native $1{,}024$-dimensional embeddings with symmetric multi-positive pairs while masking self and unresolved pairs.
Our model instead predicts the $512$-dimensional behavior vector and applies the $128$-dimensional projection and complementary reconstruction of \eqnref{eq:app-completion}.
Because our model additionally receives behavior-vector supervision, this experiment tests transfer of the construction to a stronger language backbone rather than providing a supervision-matched ablation.

Four $1{,}000$-update pilots per condition select learning rate and temperature for InfoNCE or pair weight for our model.
Final models use the same family-separated data, three seeds, $5{,}000$ updates, batch size $128$, and validation every $500$ updates.
A predefined convergence rule extends all conditions together when final mean development improvement exceeds $0.002$.
Because this experiment uses the same held-out test cohort as the BERT study, we treat it as a backbone extension rather than an independent replication.
The results in \tabref{tab:language-qwen} show that the behavior-defined quotient construction remains effective with the larger backbone.

\begin{table}[htbp]
\centering
\setlength{\tabcolsep}{4pt}
\resizebox{0.85\linewidth}{!}{%
\begin{tabular}{@{}lcccccccc@{}}
\toprule
& \multicolumn{2}{c}{Original} & \multicolumn{2}{c}{Paraphrases} & \multicolumn{2}{c}{Negation/quantity} & \multicolumn{2}{c}{Compositions} \\
\cmidrule(lr){2-3}\cmidrule(lr){4-5}\cmidrule(lr){6-7}\cmidrule(lr){8-9}
Representation & AUROC $\uparrow$ & FPR$_{95}$ $\downarrow$ & AUROC $\uparrow$ & FPR$_{95}$ $\downarrow$ & AUROC $\uparrow$ & FPR$_{95}$ $\downarrow$ & AUROC $\uparrow$ & FPR$_{95}$ $\downarrow$ \\
\midrule
InfoNCE
& $0.9802$ & $0.075$ & $0.9998$ & $\mathbf{0.000}$ & $0.9971$ & $0.001$ & $0.9730$ & $0.179$ \\
\textbf{\textit{Ours}}
& $\mathbf{0.9995}$ & $\mathbf{0.005}$ & $\mathbf{0.9999}$ & $\mathbf{0.000}$ & $\mathbf{0.9999}$ & $\mathbf{0.000}$ & $\mathbf{0.9995}$ & $\mathbf{0.001}$ \\
\bottomrule
\end{tabular}%
}
\caption{Additional language equivalence results with the fully fine-tuned Qwen3-Embedding-0.6B backbone.
Values are three-seed means on a $0$-$1$ scale.
Best results are \textbf{bolded}, including ties at the displayed precision.}
\label{tab:language-qwen}
\vspace{-6mm}
\end{table}

\paragraph{Evaluation metrics.}
Similarity is negative Euclidean distance between unit-normalized codes.
FPR$_{95}$ is the minimum ROC false-positive rate at recall of at least $95\%$, computed separately for each seed and subset before averaging.

\subsection{Planar-arm experiment}
\label{app:planar}

\subsubsection{Task, reference, and learned geometry}
\label{app:planar-system}\label{app:planar-geometry}
For $x\in\mathbb T^n$, use Euclidean angular metric, $\gamma_j=\sum_{a\le j}x_a$, and
\begin{equation}
 p(x)=\sum_{j=1}^n\ell_j(\cos\gamma_j,\sin\gamma_j)^\top,\qquad
 \mathcal C(x)=\frac1n\sum_j[1-\cos(x_j-x_{{\rm rest},j})].
 \label{eq:app-planar-kinematics}
\end{equation}
Lengths are $(0.45,0.35,0.20)$ for three joints and $(0.40,0.40,0.12,0.08)$ for four.
Targets lie in the annulus $[0.35,0.55]$.
The obstacle is a disk centered at $(0.24,0.10)$ with effective radius $0.075$, tested against every link segment.
The rest vector is $(0.4,-0.8,0.6,-0.3)$, truncated as needed, and the reference is uniform angular volume.
Position fibers have regular dimension $n-2$.
Feasibility restricts the sampling law without redefining endpoint equivalence.

For convenience in the experiments, we use the inverse-temperature parameter \(\beta = 1/\tau\), with \(\beta=0\) denoting no cost preference.
Independent reference quadrature parameterizes distal absolute angles $\gamma_3,\ldots,\gamma_n$ and both analytic elbow branches, with weights
$\mathbf1_{\mathcal A}(x)e^{-\beta\mathcal C(x)}/|\ell_1\ell_2\sin x_2|$.
This already accounts for the reference-coordinate change of measure.
Reference IK, derivatives, and component labels do not train the learned outcome map or construct its generation banks.

\paragraph{Outcome training.}
The map takes $(\sin x,\cos x)$ through four width-$256$ SiLU hidden layers to two outputs.
The fixed split has $80{,}000/10{,}000/10{,}000$ uniformly sampled configurations.
Original fits use $50{,}000$ updates, batch $2{,}048$, AdamW learning rate $3\times10^{-4}$, weight decay $10^{-6}$, cosine decay, gradient clipping at $1$, and validation endpoint MSE for selection.
Learned geometry uses $q=\widehat B$, with no compression, and differentiates this frozen map.
Exact geometry uses analytic kinematics.

The refinement warm-starts the map using the same observed triples
$x^0=x$, $x^\pm=\operatorname{wrap}(x\pm hv)$, $y^a=p(x^a)$ for every control, where $h=0.01$ and one random unit $v$ is fixed per center.
\begin{equation}
 \mathcal L_{\rm geom}=\mathbb E\!\left[
 \frac16\sum_{a\in\{0,+,-\}}\|q(x^a)-y^a\|^2+
 \frac{\lambda_{\rm dir}}2\left\|Dq_xv-\frac{y^+-y^-}{2h}\right\|^2\right].
 \label{eq:method-geometry-loss}
\end{equation}
There are $240{,}000$ training observations.
Each $\lambda_{\rm dir}\in\{0,0.1,1\}$ receives $15{,}000$ updates at learning rate $10^{-4}$, selected by validation endpoint MSE.
The target uses observed differences, not analytic Jacobians.
A $C^3$ directional Taylor expansion bounds difference bias by $Kh^2/6$ when the third derivative is bounded by $K$.
Uniform directions satisfy
$\mathbb E_v\|(Dq-Dp)v\|^2=\|Dq-Dp\|_F^2/n$.
A finite set of such labels does not certify uniform derivative accuracy.

\paragraph{Task-dependent rank.}
A separate four-output context-conditioned model fits
$B_{\rm pos}=(p_1,p_2,0,0)$, a duplicate position context,
$B_{\rm pose}=(p_1,p_2,\cos\gamma_n,\sin\gamma_n)$, and
$B_{\rm gate}=(p_1,p_2,g(p_1)\cos\gamma_n,g(p_1)\sin\gamma_n)$ with $g(a)=\mathbf1[a>0]$.
Position and pose have generic ranks two and three.
The gated task changes rank across its two smooth regions.
Points with $|p_1|\le0.02$ are excluded only from smooth differential metrics.
At the fixed primary relative singular-value threshold $0.03$ (audit thresholds $0.01,0.03,0.10$), four-joint rank accuracy is $99.7\%$ for position and $85.6\%$ for the gated task.
This outcome-regression study is separate from fixed-position generation and the MNIST objective.

\subsubsection{Local decoder, training targets, and generation}
\label{app:planar-charts}\label{app:planar-flow}
The original split uses $256/32/64$ training/validation/test endpoints per setting, seeds $0,1,2$, training preferences $\beta\in\{0,1,4\}$, and main evaluation at $\beta=1$.
For each target, project $1{,}024$ random angular configurations using up to $30$ minimum-norm Newton steps, tolerance $2\times10^{-6}$, step cap $0.4$, backtracking, and singular-value floor $10^{-5}$.
Feasible projected anchors initialize a farthest-point cover.
SVD of $Dq$ supplies frames.
The local decoder uses locally wrapped joint coordinates.
Horizontal correction allows $12$ iterations, residual tolerance $3\times10^{-6}$ in the original float32 evaluation, and norm limit $0.7$.
The initial radius $0.9$ shrinks by $0.65$ on failed shell tests, followed by coverage repair.

Normalize $\widetilde\alpha_i(x)=[1-\|\operatorname{wrap}(x-x_i)\|^2/(0.75R_i)^2]_+^2$ across local decoders where the denominator is positive.
Each local decoder receives $N_i=256$ raw proposals from $r_i=\mathcal N(0,0.6^2I)$.
With acceptance indicator $A_{in}$, its bank uses
\begin{equation}
 W_{in}=\frac{A_{in}\alpha_i(\varphi_i(u_{in}))j_i(u_{in})e^{-\beta\mathcal C(\varphi_i(u_{in}))}}
 {J_q(\varphi_i(u_{in}))r_i(u_{in})},\quad
 \widehat Z_i=N_i^{-1}\sum_nW_{in},\quad w_{in}=W_{in}/\sum_mW_{im}.
 \label{eq:app-planar-bank}
\end{equation}
Rejected proposals keep zero weight, and zero-mass local decoders are omitted.
Finite root, inverse-coordinate, and coverage checks approximate valid support rather than certify complete coverage.
The target adds independent coordinate noise with standard deviation $0.03$.

The local geometry encoder has width $128$ and one four-head attention layer, receiving periodic anchors, vertical projectors, endpoint, $\beta/4$, obstacle flag, and radii.
A three-hidden-layer width-$256$ SiLU network with $32$ sinusoidal time features predicts ambient carrier velocity, projected by $V_iV_i^\top$ (\appref{app:carrier}).
A separately parameterized local geometry encoder and scalar head predict masses, trained by cross-entropy against normalized bank masses.
Generators and original mass heads use $30{,}000$ updates, batch $512$, AdamW learning rate $2\times10^{-4}$, and weight decay $10^{-5}$.
Validation uses each family's loss plus $0.1$ local-mass KL on eight fixed validation targets, selecting within each family.
Inference constructs the local decoders, predicts masses, integrates a Gaussian source for $32$ Heun steps, and decodes.
It requires geometry queries and root solves.

\paragraph{Comparison implementations.}
\label{app:planar-comparisons}
The main baselines in \tabref{tab:planar-comparisons} receive the target, obstacle, and preference, but no local reference configurations, local probabilities, or implicit decoder during generation.
FM uses a standard Gaussian source in joint space, while RFM uses a uniform source in periodic joint angles and shortest wrapped geodesic interpolation.
Both fit the same weighted training targets after the original $0.03$ local-coordinate smoothing and implicit decoding.
Thus the target preparation is shared, even though the local geometric construction is not supplied during generation.
The networks use width $256$, $30{,}000$ updates, batch $512$, learning rate $2\times10^{-4}$, and validation-only selection.
Main-baseline PCFM applies one damped Newton correction per update, with damping $10^{-6}$ and guided interpolation disabled, followed by the common final projection.
FM and RFM use $32$ Heun steps, while PCFM uses $64$ updates, giving $64$ velocity evaluations in each case.
Numerical corrections require additional quotient-map and Jacobian evaluations.

\subsubsection{Evaluation and transport ablations}
\label{app:planar-results}
Table~\ref{tab:planar-comparisons} requests $2{,}048$ outputs per endpoint at $\beta=1$ and reports three-seed means over $64$ targets.
Physical success requires endpoint error below $10^{-3}$ of total reach, finite output, collision-free links, and numerical validity.
Periodic SW$_1$ averages $64$ one-dimensional Wasserstein distances after embedding $(\sin x,\cos x)$ and is not intrinsic arclength distance.
The three-joint CDF $W_1$ in Table~\ref{tab:planar-law-uncertainty} instead uses
$\omega=\operatorname{wrap}(\sum_jx_j-\operatorname{atan2}(z_2^\star,z_1^\star))$ on $[-\pi,\pi)$.
These metrics have different scales.
SW$_1$ includes all returned configurations, including finite failures, and is undefined if any output is nonfinite.
Component TV retains an invalid-return category.
Success and distribution error must therefore be read together.

\begin{table}[t]
\centering
\resizebox{0.6\linewidth}{!}{%
\begin{tabular}{lccc}
\toprule
Method & 3 Joint & 3 Joint+obs. & 4 Joint\\
\midrule
w/o coarea & $0.1297\pm0.0012$ & $0.1738\pm0.0019$ & $0.0438\pm0.0003$\\
w/o volume & $0.0725\pm0.0016$ & $0.1053\pm0.0097$ & $0.0351\pm0.0012$\\
Ours & $0.0560\pm0.0026$ & $0.0806\pm0.0112$ & $0.0275\pm0.0007$\\
\bottomrule
\end{tabular}%
}
\caption{Probability-correction ablation at $\beta=1$, with means and sample standard deviations across three seeds.
Errors are CDF $W_1$ for three joints and periodic sliced $W_1$ for four joints.}
\label{tab:planar-law-uncertainty}
\end{table}

The separate probability ablation in \tabref{tab:planar-law-uncertainty} reports means and sample standard deviations across three seeds.
Removing coarea or decoder-induced volume changes the distribution despite using the same implicit constraint.
Its scores and seed deviations describe this separate ablation, not the main comparison in \tabref{tab:planar-comparisons}.

\subsubsection{Moving-target dynamics}
\label{app:planar-dynamics}
\begin{table}[t]
\centering
\resizebox{0.45\linewidth}{!}{%
\begin{tabular}{lccc}
\toprule
Velocity model & $e_{\rm struct}\downarrow$ & $e_{\rm pred}\downarrow$ & $e_{\rm phys}\downarrow$\\
\midrule
Ambient & $3.21\mathrm{e}{-3}$ & $4.14\mathrm{e}{-5}$ & $3.29\mathrm{e}{-3}$\\
Horizontal only & $3.79\mathrm{e}{-3}$ & $4.14\mathrm{e}{-5}$ & $3.86\mathrm{e}{-3}$\\
Soft constraint & $2.72\mathrm{e}{-3}$ & $4.14\mathrm{e}{-5}$ & $2.80\mathrm{e}{-3}$\\
Ours (projectable) & $8.37\mathrm{e}{-9}$ & $4.14\mathrm{e}{-5}$ & $4.28\mathrm{e}{-5}$\\
\midrule
Equality proj. & $8.37\mathrm{e}{-9}$ & $4.14\mathrm{e}{-5}$ & $4.28\mathrm{e}{-5}$\\
Proj. (early) & $1.24\mathrm{e}{-8}$ & $2.57\mathrm{e}{-3}$ & $2.57\mathrm{e}{-3}$\\
\bottomrule
\end{tabular}%
}
\caption{Four-joint moving-target dynamics with learned geometry.
Three-seed mean squared errors.
Equality projection is algebraically identical to ours, and early uses an undertrained quotient field.}
\label{tab:planar-dynamics}
\vspace{-5mm}
\end{table}

A separate supervised velocity study freezes the outcome map and uses physical time $s\in[0,1]$.
For endpoint pair $(z_0,z_1)$, curvature $\kappa$, and unit normal $n_\perp$, define
\begin{equation}
 a(s)=3s^2-2s^3,\quad
 z_{\rm ref}=z_0+a(s)(z_1-z_0)+\kappa\sin(\pi a(s))n_\perp,\quad
 b^*=\dot z_{\rm ref}+2(z_{\rm ref}-z).
 \label{eq:app-planar-moving-target}
\end{equation}
Short straight, long straight, and long curved families use $256/32/64$ train/validation/test path pairs per arm, with seeds $0,1,2$.
Endpoint angular separation is $0.2$ radians for short paths and $1$ radian for long paths.
Curved paths use $|\kappa|=0.02$.
A three-layer width-$64$ SiLU model $b_\chi(z,s,z_0,z_1,\kappa)$ fits $b^*$ on $65{,}536$ examples for $8{,}000$ updates, batch $512$, selected by validation MSE.
The early control freezes its checkpoint after $250$ updates and keeps the same structural lift.
A separate three-layer width-$128$ SiLU joint field $f_\nu$ receives $(\sin x,\cos x,s,\alpha/4,b_\chi)$.
Here $\alpha\in\{0,1,2,4\}$ weights
$w_j=-\sin(x_j-x_{{\rm rest},j})+0.25\cos(2\pi s+0.7j)$.
During training $\widetilde b=b_\chi+0.1\epsilon$, $\epsilon\sim\mathcal N(0,I_2)$, and the target is $L_x\widetilde b+\alpha P_x^Vw$.
Analytic IK supplies $131{,}072$ training joint states shared across controls, while operators use the stated frozen learned or exact map.
Both networks use AdamW with learning rate $3\times10^{-4}$ and weight decay $10^{-5}$.
The joint field additionally uses clipping at $5$ and cosine decay to $0.1$ of the initial rate.

Ambient and soft models receive $12{,}000$ updates minimizing
$\mathbb E[\|f_\nu-(L_x\widetilde b+\alpha P_x^Vw)\|^2/n+
\lambda_{\rm dyn}\|Dq_xf_\nu-\widetilde b\|^2/2]$.
Select $\lambda_{\rm dyn}\in\{0,1,10,100\}$ by validation velocity plus projectability MSE, with zero denoting Ambient.
Inference uses unperturbed $b_\chi$, comparing direct, horizontal-only, soft, and structural fields $L_xb_\chi+P_x^Vf_\nu$.
Equality-constrained projection is algebraically identical to the structural field by \eqnref{eq:app-planar-qp}.

Each test path starts from $32$ representatives and uses $64$ Heun steps, with time averages using trapezoidal quadrature.
With $\bar z_\chi(s)$ independently integrating the quotient ODE, the main metrics are
\begin{equation}
 \begin{aligned}
 e_{\rm struct}&=\mathbb E_{s,j}\|q(x_j(s))-\bar z_\chi(s)\|^2,&
 e_{\rm pred}&=\mathbb E_s\|\bar z_\chi(s)-z_{\rm ref}(s)\|^2,\\
 e_{\rm phys}&=\mathbb E_{s,j}\|p(x_j(s))-z_{\rm ref}(s)\|^2.
 \end{aligned}
 \label{eq:app-planar-dynamic-metrics}
\end{equation}
Structural consistency, requested-path prediction, and physical tracking are different properties.
In \tabref{tab:planar-dynamics}, projectable dynamics reduces structural error from $2.72\times10^{-3}$ for the soft constraint to $8.37\times10^{-9}$, and physical error from $2.80\times10^{-3}$ to $4.28\times10^{-5}$, with the same quotient-prediction error.
Horizontal projection alone removes directions without fixing the induced quotient velocity.
Equality projection agrees with ours by \eqnref{eq:app-planar-qp}, while the early quotient field retains low structural error but gives higher physical error.
These tests do not establish a time-varying Gibbs marginal or collision-free execution of the generated static configurations.

\subsection{Spatial-arm experiment}
\label{app:spatial}

\paragraph{Task and geometry.}
The Panda benchmark generates static seven-joint configurations for full end-effector pose, with one-dimensional regular fibers.
Joint coordinates are normalized by midpoint and half-range without wrapping.
The reference is uniform volume in this bounded joint box, restricted by joint limits and the declared collision model.
Posture cost is mean squared normalized displacement from the midpoint.
Targets are forward poses of feasible configurations sampled uniformly in $[-0.99,0.99]^7$.
The free scene has no external obstacle.
Clutter cycles through one axis-aligned box with center/half-size
$(0.45,0,0.35)/(0.065,0.12,0.10)$ or $(0.38,\pm0.28,0.40)/(0.09,0.06,0.13)$, in meters.
Bullet checks the Panda collision meshes with the model's self-collision exclusions, fingers fixed at $0.04$\,m, and the hand TCP.
Penetration beyond $10^{-8}$\,m counts as collision.
Pose residuals concatenate position in meters and rotation-log coordinates in radians with unit relative scale.
Exact geometry uses analytic kinematics, while learned geometry differentiates a frozen pose-valued network.
The latter has four width-$512$ SiLU layers, takes normalized joints and sine/cosine angles, and predicts position plus two orthonormalized rotation columns.
The structural rank bound of six is not learned rank discovery.

Observed triples supply $600{,}000$ outcomes from $200{,}000$ training centers, with no analytic Jacobian labels.
Symmetric unit-direction perturbations use step $0.01$ in normalized joints, reduced near box boundaries.
The map uses $120{,}000$ updates, batch $4{,}096$, AdamW learning rate $3\times10^{-4}$, weight decay $10^{-6}$, gradient clipping at $5$, and a cosine schedule ending at $0.1$ of the initial rate.
Position/rotation-entry weights are $100/1$ for outcome and directional-difference losses, with the latter weighted by $1$.
Weighted validation outcome MSE selects the checkpoint.
The learned sampler never uses true pose accuracy as an acceptance criterion.

\paragraph{Local geometry and generator protocol.}
Each scene has $256/32/64$ nominal train/validation/test requests, with seeds $0,1,2$.
Within each seed, comparisons share the available training banks.
Evaluation covers $64$ validation and $128$ test requests across the two scenes, retaining the requested sample counts in the validity denominator.
Training preferences are $0,8,32$.
The original evaluation additionally uses $1,4,16$, while Table~\ref{tab:spatial-main-results} reports $\beta=1$.

Local decoder construction uses projected starts, local exploration and continuation, inverse-coordinate support checks, and at most $1{,}024$ local decoders.
Dense training banks use $256$ proposals per local decoder.
Deployment uses $16$ probes per local decoder for mass, coordinate-moment, cost, and acceptance features, alongside anchors, projectors, radii, target pose, and obstacle geometry.
A width-$128$, four-head attention encoder predicts local context.
The scalar velocity network has three width-$256$ SiLU layers and $32$ sinusoidal time features.
Learned logits correct probe-based log masses.
Our source standard deviation is $0.5$, with $16$ Heun steps and no target smoothing.
Thus the positive-bandwidth theorem in \appref{app:flow-proof} is not a literal theorem for this atomic endpoint.

For the exact-geometry comparison in \tabref{tab:spatial-exact-results}, the local-geometry baselines use the same map, banks, request features, and local probability-model architecture with separately fitted weights.
They receive $20{,}000$ updates, batch $512$, and common validation selection.
The objective adds $0.1$ mass cross-entropy to velocity regression.
AdamW uses learning rate $3\times10^{-4}$, weight decay $10^{-5}$, and cosine decay to $0.1$ of the initial rate.
Selection every $1{,}000$ updates uses $256$ deployed samples on four validation targets per scene, scoring joint SW$_1$ against the validation bank plus shortage fraction.
FM corrects its endpoint by final projection, while Tangent FM projects velocities and retracts both Heun stages.
PCFM adapts root-mode constraint correction~\citep{utkarsh2025physics}.
Adapted RFM uses arc-length interpolation under the induced metric of the one-dimensional fiber~\citep{chen2024riemannian}.
It predicts joint velocities with tangent projection and intermediate correction, rather than our scalar local-coordinate velocity.
Disconnected solution families use the shared local probability model, not geodesic transport between families.

\paragraph{Main comparison.}
The baselines in \tabref{tab:spatial-main-results} receive the target pose, obstacle, and preference, but no local reference configurations, local probabilities, or implicit decoder during generation.
Training uses the same weighted joint configurations, update budget, and validation requests.
FM uses a global standard Gaussian source, while RFM uses a uniform source in periodic joint angles with shortest wrapped geodesic interpolation.
For RFM, angular coordinates are physical joint angles relative to the fixed joint-limit midpoint, not normalized joint coordinates interpreted as angles.
The selected target, joint limits, and collisions remain separate constraints.
No physical target accuracy is supplied during generation.
PCFM uses one damped Newton correction per update, with damping $10^{-6}$ and guided interpolation disabled, followed by the common terminal correction.
FM and RFM use $16$ Heun steps, while PCFM uses $32$ updates, giving $32$ velocity evaluations per proposal.
The correction steps require additional geometric computation, so this does not imply equal total cost.

\paragraph{Evaluation.}
Each target/preference requests $2{,}048$ configurations with a gate capped at eight times that many proposals.
Pose SR counts returned configurations within $1$\,mm and $1^\circ$ against the requested total, with missing outputs counted as failures.
SW$_1$ compares screened outputs in full normalized joint coordinates against a reference distribution obtained by adaptive quadrature over analytic IK branches.
Unlike the planar score, it has no periodic embedding.
Screening checks learned-target, joint-limit, numerical, and collision validity, while true pose accuracy is evaluated afterward.
Pose SR therefore measures physical pose accuracy after these checks, rather than independently evaluating collision-free execution.
A nonfinite return or no accepted output makes its distribution score undefined.
Component TV is half the absolute generated/reference mass difference over disconnected reference families, assigning outputs by nearest reference configuration within normalized distance $0.05$ and retaining unassigned mass in a zero-reference category.
The quadrature parameterizes analytic IK branches by joint seven and uses adaptive feasibility intervals and coarea weights.
Refined quadrature and independent projected starts audit its coverage without certifying global completeness.
The comparison does not establish a runtime advantage or collision-free execution trajectories.

\subsubsection{Exact-geometry comparison}
\label{app:spatial-exact}
Table~\ref{tab:spatial-exact-results} removes learned-map error by supplying analytic kinematics under the original six-preference evaluation protocol.
IKFlow's conditional invertible model and GGIK's graph variational autoencoder are adapted to the same preference, scene, and training distribution~\citep{ames2022ikflow,limoyo2025generative}, with projected validation selection.
GGIK additionally receives robot-point supervision, so these external controls are reported only with exact geometry.
They need no local decoder construction during generation.
The common terminal solver permits $60$ iterations, bounded updates, and the same numerical/collision checks.
\begin{table}[t]
\centering
\resizebox{0.6\linewidth}{!}{%
\begin{tabular}{lccc}
\toprule
& \multicolumn{3}{c}{Exact geometry}\\
\cmidrule(lr){2-4}
Method & Valid (\%) $\uparrow$ & $\mathrm{SW}_1$ $\downarrow$ & Component TV $\downarrow$\\
\midrule
FM + final projection & $\mathbf{100.000}$ & $0.01621$ & $0.02942$\\
Tangent FM & $\mathbf{100.000}$ & $0.01616$ & $0.02933$\\
PCFM (adapted) & $\mathbf{100.000}$ & $0.01602$ & $0.03017$\\
RFM (adapted) & $\mathbf{100.000}$ & $0.01623$ & $0.02945$\\
IKFlow + projection & $99.696$ & $0.11668$ & $0.22438$\\
GGIK + projection & $99.346$ & $0.11441$ & $0.22373$\\
\midrule
\textit{Ours} & $\mathbf{100.000}$ & $\mathbf{0.01505}$ & $\mathbf{0.02844}$\\
\bottomrule
\end{tabular}%
}
\caption{\textbf{Fixed-target generation on the 7-DoF Panda arm with exact geometry.}
Three-seed means across 128 held-out target/scene requests and six posture preferences.
Validity counts feasible outputs within 1\,mm and $1^\circ$ against the requested total.
$\mathrm{SW}_1$ and component TV measure distribution and disconnected-component probability errors.
IKFlow and GGIK are evaluated only with exact geometry.
Bold marks column-best means.}
\label{tab:spatial-exact-results}
\vspace{-2mm}
\end{table}

Preserving the learned fiber does not by itself ensure physical target accuracy.
This comparison removes disagreement between the learned map and analytic kinematics, while retaining the question of probability assignment among equivalent configurations.

\subsubsection{Implicit correction and linear displacement}
\label{app:spatial-charts}
The matched study fixes the learned map, $128$ requests, $32$ anchors per request, both tangent signs, nine displacement fractions, and three seeds.
At $70\%$ radius, implicit correction reduces physical position error from $4.430$ to $0.638$\,mm, with $95\%$ crossed seed/request bootstrap intervals $[4.051,4.846]$ and $[0.614,0.663]$.
Orientation error decreases from $0.709^\circ$ to $0.257^\circ$ and acceptance rises from $60.53\%$ to $91.46\%$.
This is the largest tested displacement below the fixed $75\%$ support boundary.
Acceptance uses the supplied map, branch/support checks, joint limits, and collisions, not true pose error.
Valid implicit outputs meet the $10^{-9}$ learned-residual threshold, with finite failed solves retained in residual means.
This supports the horizontal correction in \eqnref{eq:method-decoder}.
\begin{figure}[t]
\centering
\includegraphics[width=0.85\linewidth]{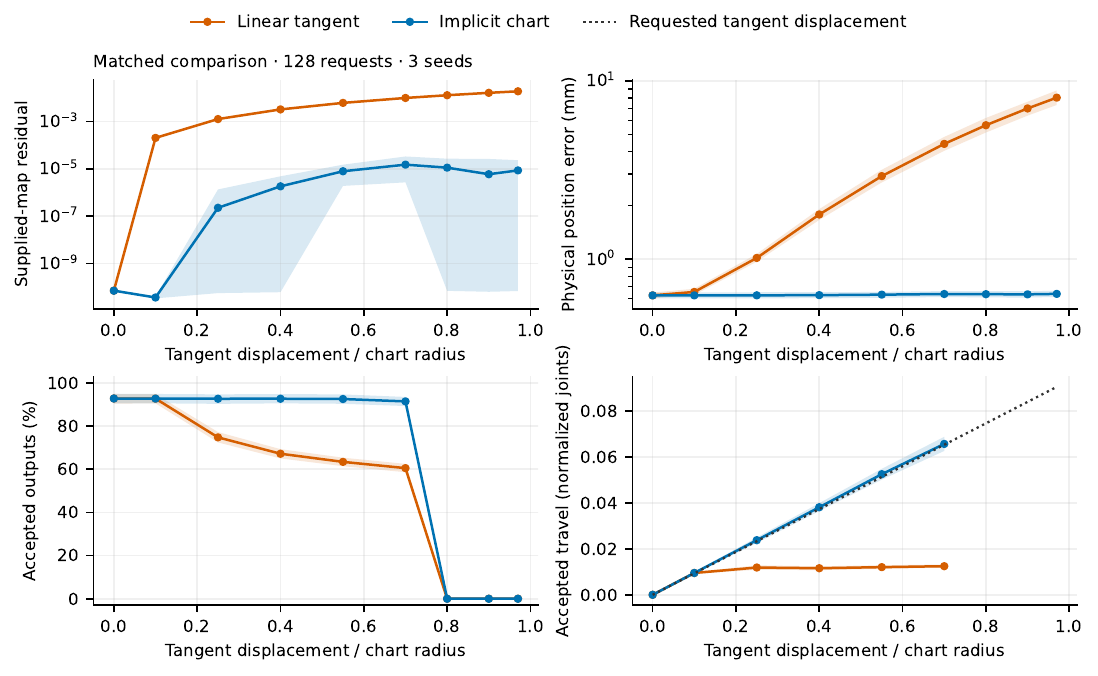}
\vspace{-3mm}
\caption{Linear displacement and implicit correction under identical learned geometry.
Shading gives $95\%$ seed/request bootstrap intervals.
All tested displacements are retained.
Above the support boundary both methods reject and accepted travel is undefined.}
\label{fig:spatial-chart-displacement}
\vspace{-6mm}
\end{figure}

\subsubsection{Probability corrections}
\label{app:spatial-probability}
\begin{wraptable}{r}{0.45\textwidth}
\vspace{-3mm}
\vspace{0pt}
\centering
\resizebox{\linewidth}{!}{%
\begin{tabular}{lccc}
\toprule
Variant & Valid (\%) $\uparrow$ & SW$_1$ $\downarrow$ & Component TV $\downarrow$\\
\midrule
w/o coarea & $100$ & $0.04424$ & $0.08051$\\
w/o volume & $100$ & $0.09961$ & $0.19085$\\
Ours & $100$ & $\mathbf{0.01505}$ & $\mathbf{0.02844}$\\
\bottomrule
\end{tabular}%
}
\caption{Probability corrections on Panda with exact geometry.
Three-seed means show different representative distributions despite equal validity.}
\label{tab:spatial-probability-ablation}
\vspace{-4mm}
\end{wraptable}

Table~\ref{tab:spatial-probability-ablation} retrains probabilities and transport with only coarea or volume removed, retaining the exact geometry, local decoders, requests, and other corrections.
This ablation uses exact geometry, separately from the learned-geometry comparison in \tabref{tab:spatial-main-results}.
Every variant returns full counts at $100\%$ validity.
Full-minus-ablation SW$_1$ differences are $-0.02919/-0.08456$ for no-coarea/no-volume, with $95\%$ crossed seed/request bootstrap intervals $[-0.03354,-0.02526]/[-0.08940,-0.08016]$, keeping preferences within request blocks.
Differences favor full in every seed and at each preference.
Mean missed reference mass is $0.0074\%$.
On shared components containing $99.59\%$ of reference probability and at least $16$ samples per method/component, weighted SW$_1$ is $0.00958/0.02721/0.05786$ for full/no-coarea/no-volume.
Thus the corrections affect probability assignment within solution families as well as across disconnected families.
Equal validity does not determine the representative distribution.

\subsubsection{Flow matching with changing quotient coordinates}
\label{app:spatial-dynamic-flow}

\paragraph{Task setup.}
For each requested path, numerical continuation constructs time-dependent anchors and local frames under the frozen outcome map.
Training and evaluation paths are separate, and the target distribution favors one or two preferred terminal configurations within the same local decoder region.
Each task uses $256/32/64$ training/validation/test paths and three flow seeds, $0,1,2$, with the learned outcome map fixed at seed $0$.
This study tests transport within the valid moving decoder region, whereas the fixed-target experiment tests probability assignment across disconnected components.

\paragraph{Moving decoder and training targets.}
Write $\varphi_{i,s}$ for the implicit decoder at normalized physical time $s$, with $q_c(\varphi_{i,s}(u))=z_s$.
The initial coordinate $U_0$ follows a bounded Gaussian source, and $U_1$ is independently drawn from the terminal weighted training bank.
Specifically, $U_0=\xi/\sqrt{1+\|\xi\|^2/2.5^2}$ with $\xi\sim\mathcal N(0,0.5^2I)$.
For the uniform ambient reference and terminal posture cost, bank weights use the decoder-induced volume and coarea factors of \eqnref{eq:method-coordinate-target}, restricted to the valid local region.
Define
\begin{equation}
 \begin{aligned}
 U_s&=(1-s)U_0+sU_1,\qquad X_s=\varphi_{i,s}(U_s),\\
 W_s&=\partial_s\varphi_{i,s}(U_s)+D_u\varphi_{i,s}(U_s)(U_1-U_0),\\
 \mathcal L_{\rm moving}
 &=\mathbb E\!\left[\frac{1}{d_i}\left\|v_{\theta,i}(U_s,s,\zeta_i)-(U_1-U_0)\right\|^2\right].
 \end{aligned}
 \label{eq:app-moving-fm-target}
\end{equation}
The expectation is over time, path context, and the paired endpoints, with $d_i$ the fiber dimension.
Inputs and velocity targets use normalization fitted on training data, with one scalar target scale per model.
Here $\zeta_i$ contains the shared path, posture, and local geometry, including the current reference anchor and its derivative.
The coordinate velocity is integrated and decoded at each time, yielding a complete joint trajectory rather than a single terminal configuration.
Differentiating the implicit constraint gives
\begin{equation}
 Dq_{c,X_s}\partial_s\varphi_{i,s}(U_s)=\dot z_s,
 \qquad
 Dq_{c,X_s}D_u\varphi_{i,s}(U_s)=0.
 \label{eq:app-moving-projectability}
\end{equation}
Thus coordinate transport cannot change the induced quotient velocity.
The decoder motion need not be horizontal, but satisfies $\partial_s\varphi_{i,s}=L_{X_s}\dot z_s+P_{X_s}^V\partial_s\varphi_{i,s}$, giving the quotient-changing and preserving structure of \eqnref{eq:method-velocity}.
These identities hold in valid regular regions, with numerical residual, rank, and support checks during integration.
The terminal distribution is evaluated separately from path preservation, without imposing a cost-sensitive marginal at every intermediate time.

\paragraph{Comparison implementations.}
Ambient FM fits the physical target $W_s$ in joint space, predicting a residual with respect to the shared moving reference.
FM with step retraction uses the same ambient training updates, with its checkpoint selected under the numerical corrections used at inference, and corrects both integration stages into the valid local decoder region on the selected fiber.
Constrained FM fits $L_x\dot z_s+P_x^Vw_\theta$ to $W_s$ and integrates its coordinate velocity through the same implicit decoder as ours.
These are controlled velocity models with the same information.
Adapted RFM~\citep{chen2024riemannian} uses the metric on the initial fiber for both position and pose motion.
For pose,
\begin{equation}
 g_{i,0}(u)=\frac{\|D_u\varphi_{i,0}(u)\|^2}{R_i^2},
 \qquad
 \ell_i(u)=\int_0^u\sqrt{g_{i,0}(a)}\,da,
 \label{eq:app-moving-rfm}
\end{equation}
where $R_i$ is the local radius.
It fits linear interpolation in $\ell_i$ between the same paired endpoints, then applies $\ell_i^{-1}$ and the shared moving decoder.
For position, write $a=u/\sqrt{1+\|u\|^2}$, $u(a)=a/\sqrt{1-\|a\|^2}$, and $F_i(a)=\varphi_{i,0}(u(a))$.
The induced metric and conditional velocity are
\begin{equation}
 \begin{aligned}
 g_i(a)&=\frac{D_aF_i(a)^\top D_aF_i(a)}{R_i^2},\\
 v_{\rm RFM}(a,s\mid a_1)&=-\frac{\|r\|^2g_i(a)^{-1}r}{(1-s)r^\top g_i(a)^{-1}r},\qquad r=a-a_1,
 \end{aligned}
 \label{eq:app-moving-rfm-position}
\end{equation}
where $a_1$ is the terminal coordinate.
The training objective is $\mathbb E[\|v_\theta-v_{\rm RFM}\|_{g_i}^2/d_i]$, with $d_i=4$ and the same target normalization.
Conditional paths are computed numerically, and $D_a u$ maps predicted velocities to $u$ coordinates for integration with the shared moving decoder.
The velocity models share network width, training budgets, and validation-only selection, with different interpolation coordinates and the same endpoint pairs.
They use three width-$256$ hidden layers and $20{,}000$ AdamW updates, batch $512$, learning rate $3\times10^{-4}$, weight decay $10^{-5}$, gradient clipping at $10$, and cosine decay to $0.1$ of the initial rate.
Validation every $2{,}000$ updates uses $64$ draws per path, selecting mean SW$_1$ plus implicit decoder reconstruction error, both divided by local radius, plus ten times the numerical failure fraction.
Initialization is also a candidate.
Every method receives the same reference information, with no additional ground-truth joint trajectory supplied to a baseline.

\paragraph{Evaluation and execution.}
All methods use $128$ Heun steps and the same $128$ initial draws for each of the $64$ test paths per seed, giving $24{,}576$ requested numerical rollouts per task and method across three seeds.
Track requires a complete, numerically valid path with physical position error below $5$\,mm at every evaluated time and, for pose, orientation error below $1^\circ$.
Failed requests and incomplete paths count as failures.
SW$_1$ compares completed terminal configurations in normalized joint coordinates against an independently computed reference distribution with the same target weighting.
It measures the terminal distribution before controller execution.
SR measures successful simulated execution of the generated joint trajectory in PyBullet under a shared joint-velocity controller, with the same tracking tolerances, joint limits, and self-collision checks.
Execution uses the first $16$ test paths and first two initial draws per seed, fixed before evaluation, giving $96$ episodes per task and method.
Invalid plans count as failures.
The controller runs at $250$\,Hz with $1$\,kHz physics, using the planned joint velocity plus joint-position error with gain $20$, the robot's velocity and effort limits, and no reset after initialization.
Analytic kinematics evaluate physical accuracy independently of the frozen learned map.
SR therefore includes failures on the fixed execution subset, while SW$_1$ is conditional on completed numerical rollouts over all test paths.

\begin{table}[t]
\centering
\setlength{\tabcolsep}{4pt}
\resizebox{0.6\linewidth}{!}{%
\begin{tabular}{lcccc}
\toprule
& \multicolumn{2}{c}{Position tracking} & \multicolumn{2}{c}{Pose tracking}\\
\cmidrule(lr){2-3}\cmidrule(lr){4-5}
Variant & SR (\%) $\uparrow$ & SW$_1$ $\downarrow$ & SR (\%) $\uparrow$ & SW$_1$ $\downarrow$\\
\midrule
\textit{Ours} & $\mathbf{98.96}$ & $\mathbf{0.01139}$ & $\mathbf{97.92}$ & $\mathbf{0.00254}$\\
w/o learned transport & $97.92$ & $0.01446$ & $\mathbf{97.92}$ & $0.01739$\\
\bottomrule
\end{tabular}%
}
\caption{\textbf{Ablation of coordinate transport.}
Fixing the local coordinate retains the moving implicit decoder.
Three-seed means with the metrics of \tabref{tab:spatial-dynamic-flow-main}.}
\label{tab:ablation-spatial-dynamic-flow}
\vspace{-5mm}
\end{table}

\paragraph{Role of learned transport.}
The control without learned transport fixes $U_s=U_0$ but retains $X_s=\varphi_{i,s}(U_0)$, so the moving decoder still follows the requested quotient path.
In \tabref{tab:ablation-spatial-dynamic-flow}, learned transport reduces terminal SW$_1$ by $21.2\%$ and $85.4\%$ for position and pose, respectively.
Without learned transport, SR is $97.92\%$ in both settings, while ours achieves $98.96\%$ for position and $97.92\%$ for pose.
These results separate high execution success from accurate probability assignment among equivalent realizations.

\subsection{MNIST generation experiment}
\label{app:mnist-generation}

\paragraph{Setup.}
This study uses the encoder of \secref{sec:experiments:representation} under the identity context, kept frozen with its full normalized 64-dimensional output.
Its geometry-prediction and transition heads (\appref{app:representation:objective}) are not used.

\paragraph{Image coordinates and metric.}
We represent an image by invertible whitened logit coordinates
\[
I=\sigma(\mu+Cx),\qquad x\in\mathbb R^{784},
\]
where $\sigma$ is the sigmoid, and $\mu$ and $C$ are computed from the pixel logits of training images.
This coordinate change does not compress the image.
It induces the fixed empirical metric
\[
M_I=D\operatorname{logit}(I)^\top(CC^\top)^{-1}D\operatorname{logit}(I),
\]
which measures image changes relative to the variation observed in the training data and becomes the identity in $x$.
Since the normalized encoder output lies on the unit sphere in $\mathbb R^{64}$, we use the 63 coordinates of a positive-hemisphere chart as quotient coordinates.
This is an invertible local coordinate change, and residuals are also checked in the original 64-dimensional representation.

\paragraph{Within-fiber generation.}
At a reference image $x_i$, let $J_i=Dq(x_i)$.
Vertical directions satisfy $J_iv=0$, and horizontal directions form their $M_I$-orthogonal complement.
We initialize candidate vertical directions from the image changes induced by the five renderer transformations of \appref{app:representation:data}, project them onto $\ker J_i$, and orthonormalize them to obtain $V_i$.
With $H_i$ spanning the horizontal complement, the local decoder is
\[
G_i(u)=x_i+V_i\rho_i(u)+H_ih_i(u),\qquad
\rho_i(u)=\frac{R_iu}{\sqrt{1+\|u\|^2}},\qquad u\in\mathbb R^5,
\]
where $h_i(u)$ is solved such that $q(G_i(u))=q(x_i)$ within numerical tolerance, following \eqnref{eq:method-decoder}.
Verified decoder outputs form a weighted bank, with weights that include the reference density, decoder volume, coarea, and proposal-density corrections of \appref{app:chart-proof}.
The bank covers a five-dimensional section of the fiber within a 68-dimensional local support, rather than the entire image-space fiber, and this study uses neither a physical cost nor a multi-chart mixture.
A fiber-coordinate flow is trained with the conditional flow-matching loss in \eqnref{eq:bg-cfm}, using $U_0\sim\mathcal N(0,0.5^2I)$ and targets drawn from the weighted bank.
At inference, Gaussian samples are integrated by the flow and decoded by $G_i$.

\paragraph{Across-fiber generation.}
We train two quotient-velocity networks, for $3\to4$ and $4\to7$.
For pairs of real training images $(I_a,I_b)$, we form the training paths
\[
I_t^{\rm data}=(1-t)I_a+tI_b,\qquad z_t^{\rm data}=q(I_t^{\rm data}),
\]
and estimate their quotient velocities $\widehat{\dot z}{}_t^{\rm data}$ by finite differences.
A network $\bar v_\theta(z,t,z_a,z_b)$ is trained in invertibly whitened quotient coordinates,
\[
\mathcal L_H=\mathbb E\big[\|W(\bar v_\theta(z_t,t,z_a,z_b)-\widehat{\dot z}{}_t^{\rm data})\|^2\big],
\]
where $W$ improves conditioning without discarding quotient coordinates.
Pixel interpolation supplies training supervision only.
Generated images are never obtained by interpolating the source and destination pixels.
At inference, the learned quotient motion is lifted to image space through the horizontal lift of \eqnref{eq:method-projectors},
\[
\dot z=\bar v_\theta(z,t,z_a,z_b),\qquad
\dot I=L_I\dot z,\qquad
L_I=M_I^{-1}Dq_I^\top\big(Dq_IM_I^{-1}Dq_I^\top\big)^{-1},
\]
which selects the minimum-metric-norm image velocity that realizes the requested quotient velocity.
Numerically, we advance the quotient flow and then solve for the next image within the current horizontal basis, $x_{k+1}=x_k+H_ka_k$ with $q(x_{k+1})\approx z_{k+1}$, using adaptive steps, rank checks, and trust bounds.
This is a discretization of the horizontal lift and does not guarantee exact continuous horizontality between saved states.

\begin{figure}[h]
    \centering
    \begin{subfigure}[t]{0.3\textwidth}
        \centering
        \includegraphics[width=\linewidth,trim=292pt 113pt 368pt 120pt,clip]{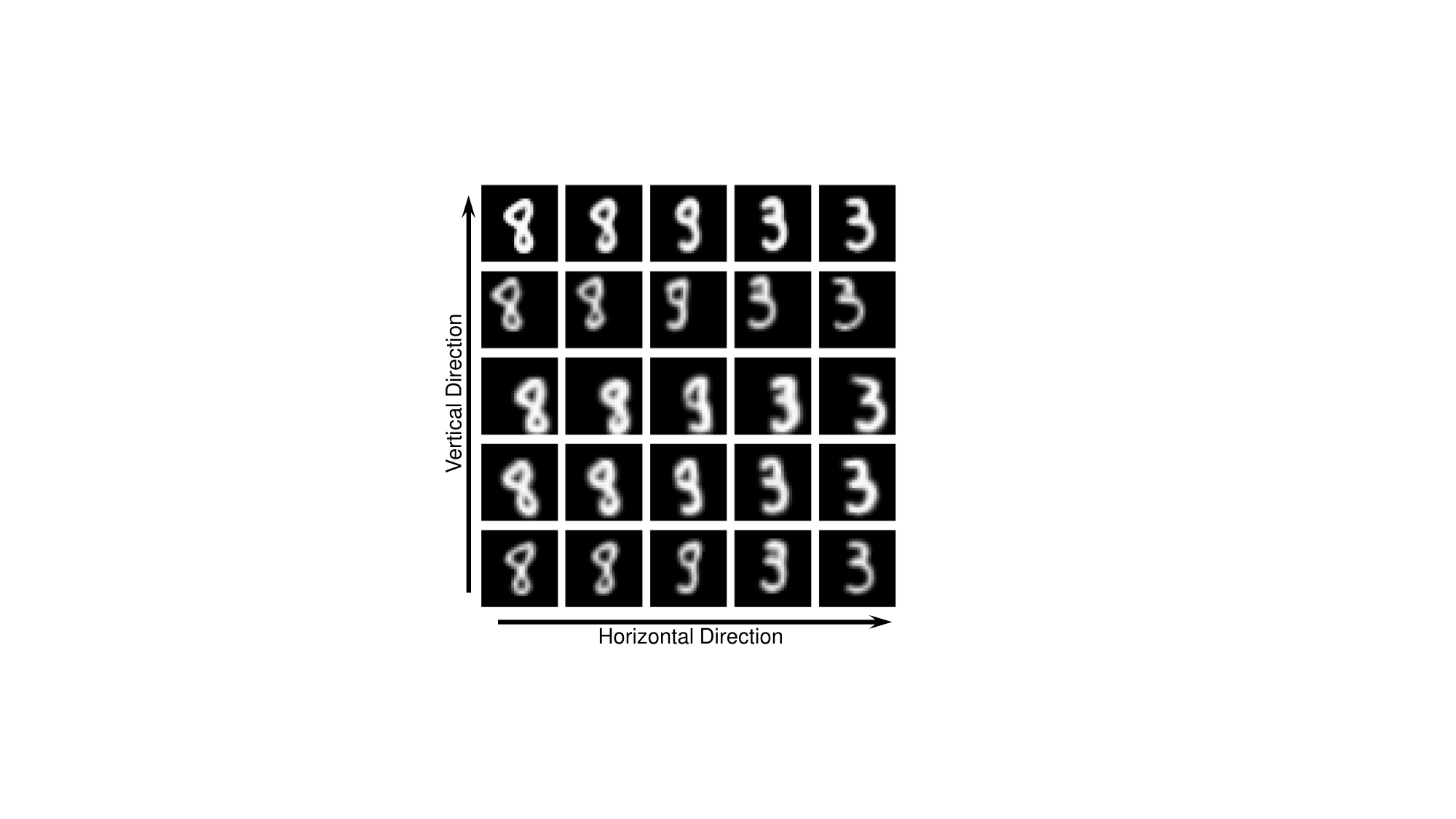}
        \vspace{-4mm}
        \caption{{\fontsize{8}{9}\selectfont\textbf{8 $\rightarrow$ 3}}}
    \end{subfigure}
    \hspace{0.06\textwidth}
    \begin{subfigure}[t]{0.3\textwidth}
        \centering
        \includegraphics[width=\linewidth,page=13,trim=292pt 113pt 368pt 120pt,clip]{fig/experiment_figure_mnist_gen_0_6.pdf}
        \vspace{-4mm}
        \caption{{\fontsize{8}{9}\selectfont\textbf{0 $\rightarrow$ 6}}}
    \end{subfigure}
    \vspace{-1mm}
    \caption{\textbf{Additional MNIST Generation Results.} Layout as in \figref{fig:mnist-generation}.}
    \label{fig:mnist-generation-extra}
\end{figure}

\paragraph{Additional results.}
\figref{fig:mnist-generation-extra} shows additional examples from 8 to 3 and from 0 to 6, in the same layout as \figref{fig:mnist-generation}.

\newpage

\end{document}